\documentclass{article}

\usepackage{microtype}
\usepackage{graphicx}
\usepackage{subfigure}
\usepackage{booktabs} 

\usepackage{hyperref}
\usepackage{dutchcal}

\usepackage[accepted]{icml2025}

\usepackage{amsmath}
\usepackage{amssymb}
\usepackage{mathtools}
\usepackage{amsthm}

\usepackage[capitalize,noabbrev]{cleveref}

\theoremstyle{plain}
\newtheorem{theorem}{Theorem}[section]

\theoremstyle{definition}

\theoremstyle{remark}

\usepackage[textsize=tiny]{todonotes}

\newcommand{\R}{\mathbb{R}}

\newcommand{\cZ}{\mathcal{Z}}
\newcommand{\cz}{\mathcal{z}}
\newcommand{\cX}{\mathcal{X}}
\newcommand{\cx}{\mathcal{x}}
\newcommand{\cy}{\mathcal{y}}

\newcommand{\ch}{\mathcal{h}}
\newcommand{\cH}{\mathcal{H}}
\usepackage[table]{xcolor}
\usepackage{tikz}
\usetikzlibrary{positioning, arrows.meta}
\icmltitlerunning{Amortized Mesh Adaptation on Surfaces using Graph Neural Diffusion}

\begin{document}

\twocolumn[
\icmltitle{Amortized Mesh Adaptation on Surfaces using Graph Neural Diffusion}

\icmlsetsymbol{equal}{*}

\begin{icmlauthorlist}
\icmlauthor{Erik Jansson}{cams}
\icmlauthor{James Rowbottom}{cams}
\icmlauthor{Chris Budd}{bath}
\icmlauthor{Carola-Bibiane Schönlieb}{cams}
\icmlauthor{Georg Maierhofer}{cams}
\end{icmlauthorlist}

\icmlaffiliation{cams}{Department of Applied Mathematics and Theoretical Physics, University of Cambridge, Cambridge, United Kingdom}
\icmlaffiliation{bath}{Department of  Mathematical Sciences, University of Bath, Bath, United Kingdom}

\icmlcorrespondingauthor{Erik Jansson}{eoj23@cam.ac.uk}
\icmlcorrespondingauthor{Georg Maierhofer}{gam37@cam.ac.uk}

\icmlkeywords{Machine Learning, ICML}

\vskip 0.3in
]



\printAffiliationsAndNotice{}  

\begin{abstract}
Many important challenges in modern scientific computing involve simulations on surfaces, including atmospheric fluid dynamics on a sphere in weather forecasting and membrane simulations in computational biology. Surface finite element methods (SFEM) are widely used to solve partial differential equations in these settings. However, balancing computational cost and accuracy remains challenging, with the choice of computational mesh playing a central role in this trade-off. 
Classical surface mesh relocation methods are restricted by their cost and by the surfaces they apply to.
We provide an amortized mesh relocation algorithm for level set surfaces that adapts the computational mesh based on a graph neural network moving the nodes via attention-weighted diffusion, combined with a projection-retraction scheme to guarantee that the nodes remain on the surface. It is trained on the FEM error itself via adjoint calculations. The network is trained on simple constructed elliptic problems only. 
We supplement our methodology with a condition that guarantees that a diffusion step cannot tangle the mesh and numerical experiments demonstrating performance, including transfer and generalisation across mesh sizes, geometries, topologies, and problem types, including learned surfaces and time-evolving surfaces.
\end{abstract}
 
\section{Introduction}
Finite element methods are a cornerstone of modern scientific computing. They are used to approximate solutions to partial differential equations, and offer robustness, high-quality software and rigorous numerical guarantees. 
While originally formulated for problems on flat domains, there is a  need to solve PDEs on surfaces for example in applications in fluid dynamics, the modelling of biological processes on membranes or topology optimization  \cite{Reuther2018, Elliott2012, Elliott2010,Deng2020}.
This has led to the development of methods that accommodate geometric settings, see for instance cut finite elements, boundary element methods or surface finite elements, see \citet{Dziuk2013} for a survey of the latter.

Among these, surface finite elements (SFEM), originally developed by \citet{Dziuk1988}, in which the curved surface is triangulated with flat triangles, provide a numerically appealing framework that allows for comparatively easy implementation and algorithm analysis, but which comes at the price of inducing a geometric error stemming from the surface discretization. 

SFEM, for all its many benefits, suffers from one central drawback which it shares with many other FEM approaches. This is the importance of the mesh quality for accurate results, and the balance that one needs to strike between computational cost and mesh resolution. 
A fine mesh leads to higher accuracy, but to an increase in solver cost. 
To remedy this, a long-standing line of research in finite elements is mesh adaptivity. 
It is based on refinement, that is, adding nodes, or relocation, i.e., to move nodes to better locations, to capture important solution features while balancing computational cost and accuracy. 
Classical approaches for r-adaptivity on surfaces, such as Monge--Ampère based methods \cite{Weller2016,McRae2018} require explicit knowledge of geodesics or good approximations of them, meaning that they are applicable only in simple cases like the sphere, whereas the surface moving-mesh method of \citet{Kolasinski2020} obtains each adapted mesh by integrating the gradient flow of a meshing functional.
However, each new mesh requires nonlinear solves, meaning that the method is expensive. 

To address this, we introduce a learned approach to mesh relocation (r-adaptivity) which can be applied to a wide range of surfaces without knowing explicit geodesics.
One pass costs a few FEM solves, and comes with a condition under which one diffusion step cannot tangle the mesh.
The method is based on a graph neural network (GNN) architecture. 
\begin{figure*}[t]
  \centering
  \subfigure[The solution of $-\Delta_\Gamma u + Vu = 1$ on a torus, for a random potential $V$.]{%
    \includegraphics[width=0.31\textwidth]{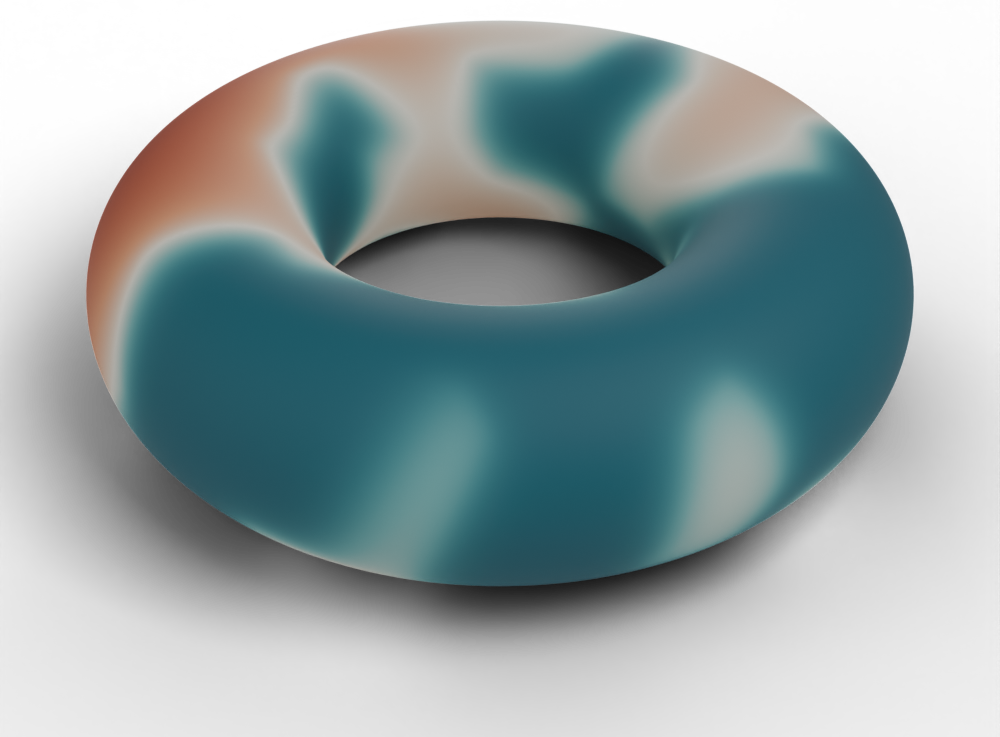}}
  \hfill
  \subfigure[The solution on the starting mesh, 4224 nodes.]{%
    \includegraphics[width=0.31\textwidth]{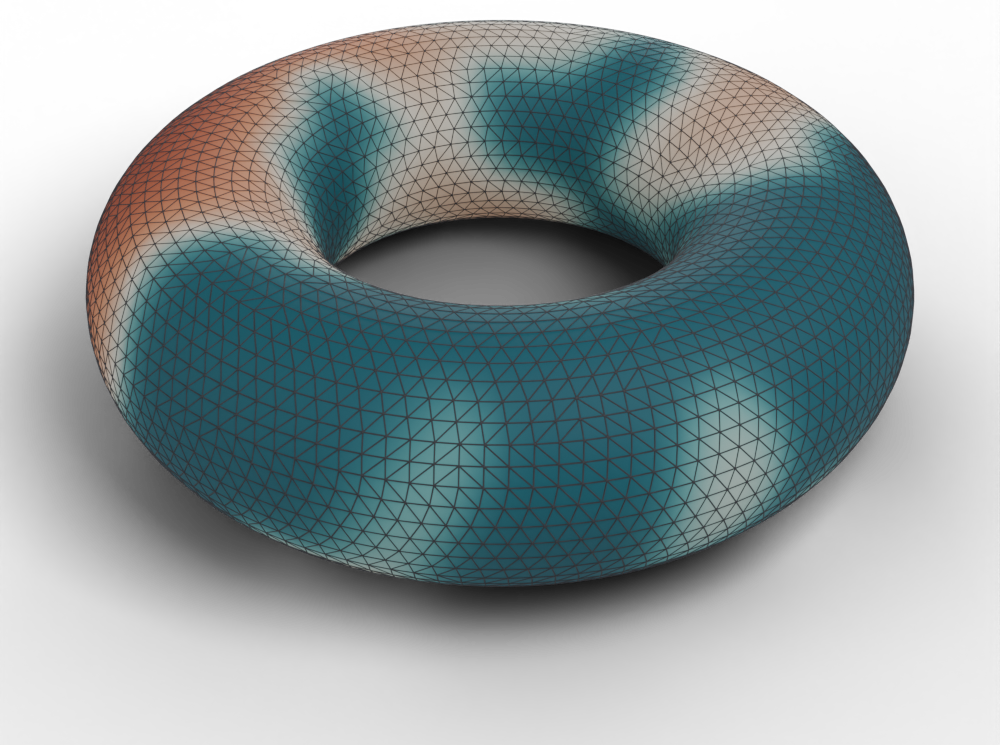}}
  \hfill
  \subfigure[The relocated mesh after one pass of the network, with cells coloured by their area relative to the starting mesh (magenta smaller, green larger). ]{%
    \begin{tikzpicture}
      \node[anchor=south west, inner sep=0] (img) at (0,0)
        {\includegraphics[width=0.31\textwidth]{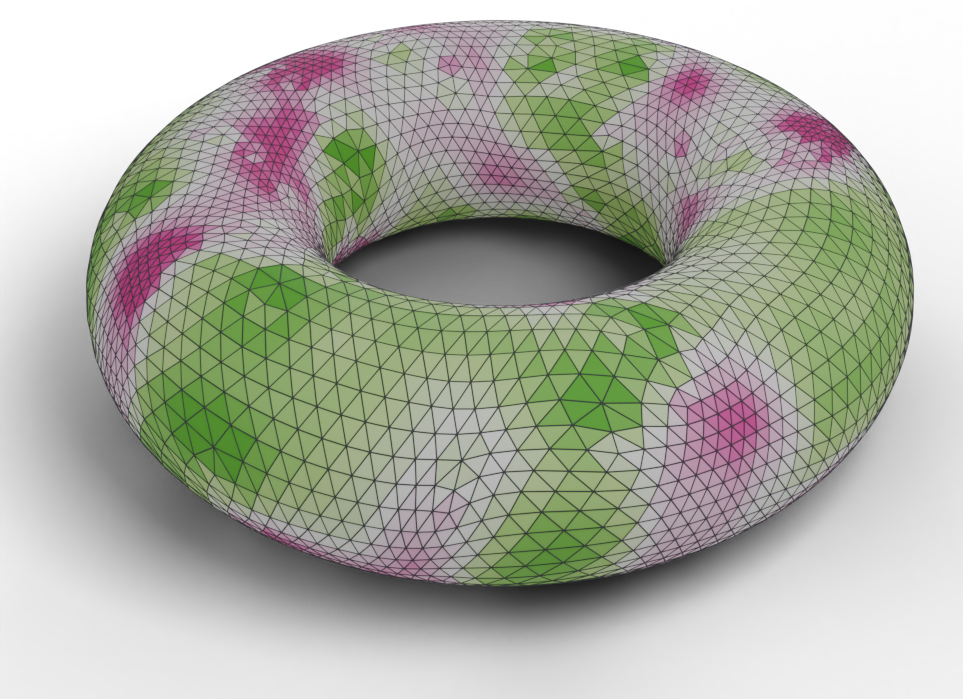}};

      \begin{scope}[x={(img.south east)}, y={(img.north west)}]

        \draw[white, thick] (0.172,0.622) circle (2.5mm);
        \begin{scope}
          \clip (0.89,0.89) circle (0.75cm);
          \node at (0.89,0.89) {
            \includegraphics[width=0.11\textwidth]{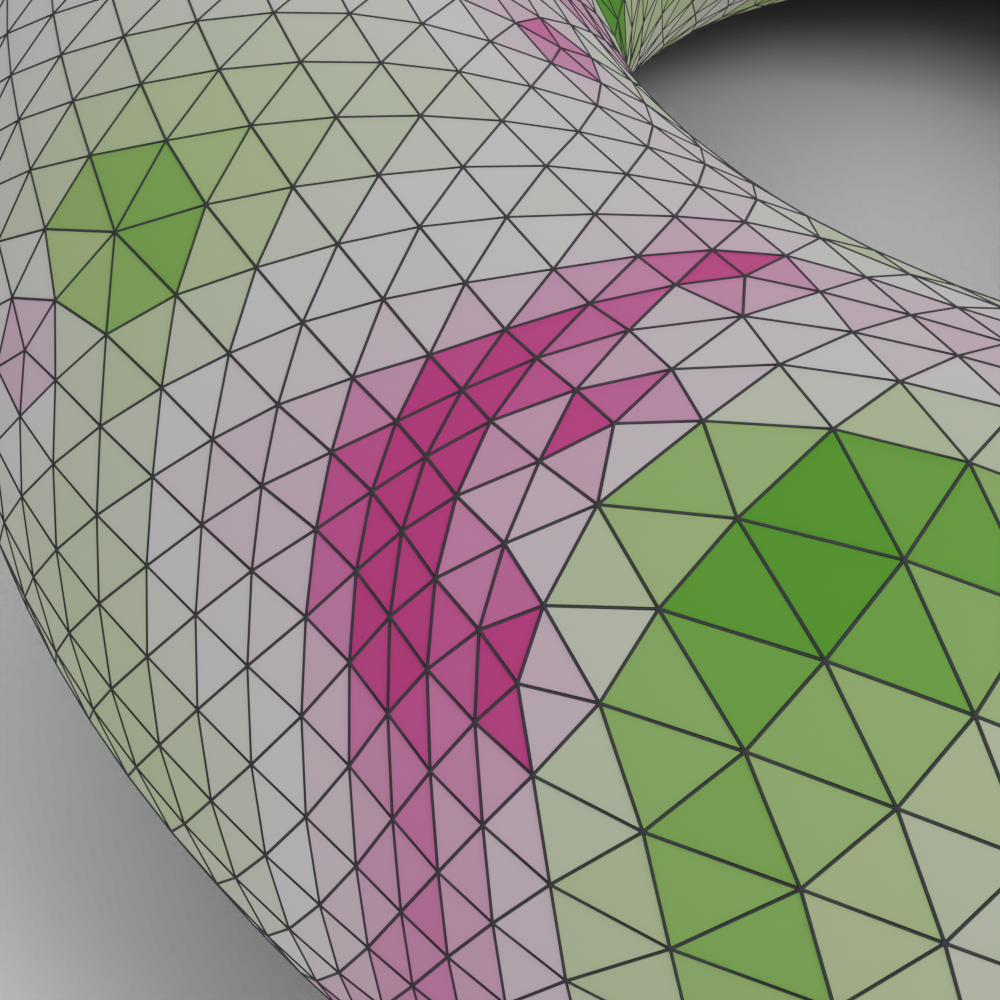}
          };
          
        \end{scope}

        \draw[white, line width=1.25mm]
          (0.89,0.89) circle (0.75cm);

      \end{scope}
    \end{tikzpicture}
  }

  \begin{minipage}{0.64\textwidth}
    \centering
    \includegraphics[width=0.36\textwidth]{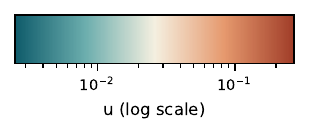}
  \end{minipage}%
  \begin{minipage}{0.33\textwidth}
    \centering
    \includegraphics[width=0.72\textwidth]{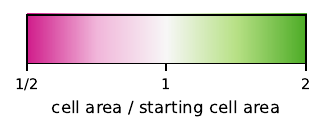}
  \end{minipage}

  \caption{Network results for the landscape function problem. The network never saw a torus or a problem of this kind and was trained only on different problems on genus 0 surfaces. One pass, taking under a second, lowers the $L^2$-error by $34.6\%$ at the same node count. }
  \label{fig:teaser}
\end{figure*}
We present an approach to mesh adaptivity that trains a GNN to generate meshes by directly minimising the error of the FEM solution computed on the new mesh.
Compared with Euclidean g-adaptivity \citep{rowbottom_adaptive2025}, we require constructing a surface-aware method, where we couple backpropagation through a diffusion-based GNN-deformer guaranteed to respect the geometry with mesh point gradients obtained through application of Firedrake-adjoint \cite{ham2019automated}, to minimise the FEM approximation error directly. 
 
\textbf{Key results.} Trained on two-bump problems on six genus-0 surfaces, one pass of the network lowers the $L^2$ error at equal node count by up to $42-58.5\%$ on surfaces it never saw, including tori, and by up to 30\% on elliptic problems of a kind it never saw. The same network, without any training on time-dependent data, halves the error of a moving-bump problem over time. On the sphere, the one surface where an optimal-transport method is available, Monge--Ampère based mesh movement is an order of magnitude slower, and on every other surface it does not apply, meaning that our suggested approach 
 is applicable to a wider range of surfaces than classical Monge--Ampère approaches and runs substantially faster. 
The method is illustrated in \Cref{fig:teaser}.

\subsection{Contributions}
Our work advances the field of mesh relocation methods on surfaces in the following ways.
\begin{enumerate}
    \item \textbf{A mesh-moving graph neural network for surface FEM,} constructed via attention-weighted graph diffusion with
        velocities projected to be tangential, combined with a retraction onto $\Gamma$ to ensure that nodes remain on the surface. It is trained on the lifted $L^2$ error through the adjoint.
        \item \textbf{A one-step non-tangling condition} for the relocated meshes generated using our novel approach, valid on a broad class of curved surfaces. 
        \item \textbf{Without retraining, it lowers the error on surfaces, problems and mesh sizes it never saw}. The network is only trained on time-independent linear problems on six different genus $0$ surfaces, but generalises to unseen surfaces, problems and mesh resolutions. 
        \item \looseness=-1\textbf{Transfer without retraining,} meaning that our method to effectively relocate meshes and reduce solver error on time-dependent problems without retraining, despite only having seen time-independent problems in training.
\end{enumerate}

\section{Related work}
\textbf{Relocation-based adaptive meshing.} Relocation-based adaptive meshing has been studied extensively in recent decades as a promising alternative to refinement for improving the accuracy and efficiency of finite element methods (FEM) \cite{huang2011adaptive,budd_adaptivity_2009}. Classical approaches to this problem include moving mesh PDEs and Monge--Amp\`ere-type methods  \cite{buddwilliams2009,budd_mongeampere_2013}. These classical approaches have seen early successes in applications to atmospheric modelling \cite{piccolo2012new} and have recently been extended to adaptive meshing on spheres \cite{McRae2018}. 
While these classical approaches generally are effective in terms of FEM error reduction, they typically rely on the solution of auxiliary equations or iterative optimisation procedures, making mesh adaption expensive, with the cost of mesh adaptation significantly exceeding the finite element solver cost of the original problem.
\textbf{Surface finite element methods (SFEM).} SFEM extends classical FEM discretisations to partial differential equations (PDEs) on curved manifolds \cite{Dziuk1988,Dziuk2013,Demlow2009}, with applications ranging from evolving biological membranes to surface fluid dynamics \cite{Elliott2012,Reuther2018}.
A key challenge for adaptive meshing on surfaces is that the optimal relocation needs to account not only for PDE solution behaviour but also for the curvature of the underlying surface. \textbf{Graph Neural Networks.} A natural framework for representing the mesh in SFEM methods are graph neural networks (GNNs) \cite{bronstein2021geometric,chamberlain2021,borde2025gnn}. Indeed, graph neural networks have been successfully used also in the context of physics emulators for unstructured physical data \cite{pfaff2021learning,maierhofer2026mesh}. GNNs provide the architectural basis for our adaptive SFEM meshing approach although, as we shall see below, we have to introduce specific architectural changes to ensure meshes remain on the surfaces that they discretise. \textbf{ML-based adaptive meshing.} Recent work has explored machine learning for accelerating mesh adaptation, including reinforcement learning approaches to adaptive mesh refinement \cite{freymuth2024swarm,foucart2023} and graph-based methods for mesh relocation \cite{song2022mn,zhang2024towards,rowbottom_adaptive2025}. The latter demonstrate that learned mesh movement can substantially reduce adaptation costs while retaining favourable error reduction properties.
However, to the best of our knowledge, no ML-based relocation method exists yet for curved surfaces. 
\section{Background and preliminaries}
\subsection{Surface problems and their discretisation}
Initially, let us consider surfaces fixed in time. 

Let $\Gamma \subset \R^3$ be a smooth closed embedded surface. 
We consider level set surfaces, that is, the case when $\Gamma = \{x \in \R^3: \phi(x) = 0 \}$ for some smooth function $\phi$.
The level set function $\phi$ can be given, or can for instance be learned from some initial mesh (cf. \cite{sitzmann2020implicit}). 

\begin{figure}[ht]
  \vskip 0.2in
  \begin{center}
    \centerline{\includegraphics[width=0.8\columnwidth]{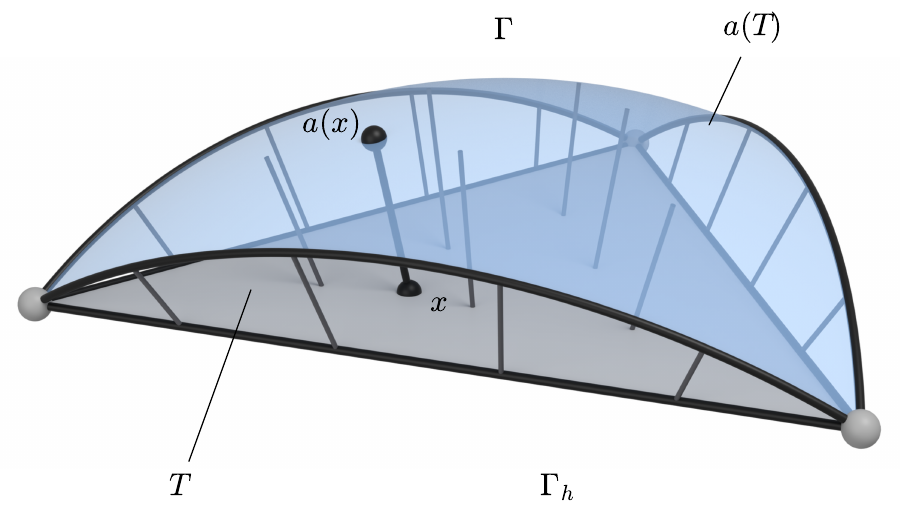}}
    \caption{Illustration of the lift that allows approximate solutions on the discretized surface $\Gamma_h$ to be compared with the true solution. The flat triangle $T$ is lifted up to the curved subset $a(T)$, along the normal directions of the true surface $\Gamma$.}
    \label{fig:lift}
  \end{center}
  \vskip -0.2in
\end{figure}

We consider partial differential equations on the surface of the form 
\begin{align}
    F(u_t,u,\nabla_\Gamma u,\Delta_\Gamma u) = 0,
\end{align}
where $\nabla_\Gamma$ and $\Delta_\Gamma$ are the surface gradient and Laplacian. 
Consider a mesh $\Gamma_h$ of $\Gamma$ consisting of flat triangles with largest cell diameter $h$.
We denote its vertex positions by $\mathcal{Z}$.  
While the nodes of $\Gamma_h$ lie on $\Gamma$, $\Gamma_h$ is a different domain and as such, computing the finite element error requires transporting the approximated solutions back onto the domain $\Gamma$.
This is known in the surface FEM literature as the \emph{lift} of a function $U\colon \Gamma_h \to \R$, which constructs $U^\ell\colon \Gamma \to \R$ by pulling back a point $x \in \Gamma$ to the unique point on $\Gamma_h$ in the surface normal direction at $x$.  
Likewise, a function on $\Gamma$ can be inverse lifted to $\Gamma_h$, denoted by $u^{-\ell}$.
We illustrate the lift in \Cref{fig:lift}.
We consider linear finite elements on $\Gamma_h$, which are the piecewise linear functions on $\Gamma_h$ with basis functions $\psi_1, \ldots \psi_{N_h}$ where $N_h \propto h^{-2}$ is the number of nodes on the surface. We denote this space $S_h$. 

The approximate solutions are computed weakly. 
Consider for instance the elliptic equation 
\begin{align*}
    -\Delta_\Gamma u(x) + V(x) u(x) = f(x),
\end{align*}
for some sufficiently regular spatially varying potential $V(x)$ and right hand side $f(x)$. 
Its surface approximation is to find the solution $U_h \in S_h$ of
\begin{align*}
    &(\nabla_{\Gamma_{h}} U_h, \nabla_{\Gamma_{h}}v_h)_{L^2(\Gamma_h)} + (V^{-\ell} U_h,v_h)_{L^2(\Gamma_h)}\\
    &\qquad = (F_h,v_h)_{L^2(\Gamma_h)},
\end{align*}
where $F_h$ is some approximation of $f$ on the approximate surface $\Gamma_h$. Note here how all gradients and inner products are taken on the discrete surfaces, and that $V$ has to be moved onto the mesh. 
Note also that in contrast with the Euclidean setting, the surface finite element method is an example of a variational crime, meaning that the normal FEM analysis, building on Galerkin orthogonality and C\'ea's lemma, cannot be applied directly and instead, a problem-tailored analysis needs to be performed. Crucially, the geometry discretization induces a geometric error that in some settings, for instance when the right-hand side is stochastic, may be difficult to absorb, leading to a loss of convergence order. 

\subsection{Relocation-based adaptivity}

Relocation-based adaptive meshing, also known as $r$-adaptivity, moves the mesh nodes while keeping the number of nodes and their connectivity fixed.
Classically, the nodes are moved to equidistribute a monitor function $m\colon \Gamma \to (0,\infty)$, large where the solution is hard to resolve, so that every cell carries the same share of $\int_\Gamma m$.
The monitor is computed from the current approximate solution, for example, it can be an arc-length monitor or one built from the recovered Hessian, which estimates the interpolation error. This heuristically clusters nodes where the solution varies rapidly.
For instance, \citet{Weller2016,McRae2018} use the monitor to construct a mapping from a reference mesh to the deformed mesh. 
As a result, the mesh is transported by a Monge--Ampère type PDE. 

We instead train a network to place the nodes so that the squared $L^2$-error between the true solution and the lift of its finite element approximation is small, that is, to minimise, on average over the training problems,
\begin{align}
    \label{eq:error}
    E(\cZ) = \|U_h(\cZ)^\ell - u\|_{L^2(\Gamma)}^2,
\end{align}
where $U_h(\cZ)$ denotes the SFEM solution on the mesh with nodes $\cZ$. 
Further, our approach is a learned velocity-based approach: the nodes evolve in pseudo-time by a graph diffusion whose weights are learned by the network.

\section{Manifold g-adaptivity}
\label{sec:network}
Consider a mesh $\Gamma_h$. It has a natural interpretation as a graph, whose nodes and edges are the vertices and
edges of the mesh. The goal is to move the nodes $\cZ$ so as to minimise the $L^2(\Gamma)$ error between the lifted
SFEM solution $U_h^\ell$ computed on the mesh with nodes $\cZ$ and the true solution, while keeping the connectivity
fixed. A learned mesh mover must constrain any movement to $\Gamma$, as the mesh otherwise no longer is a
discretization of the true surface.

The mesh deformer is a network of multi-head graph attention layers which feed into a projected graph neural diffusion network to update mesh node coordinates. 
In particular, each node carries a set of features in a vector $\cx_i$, namely its position $\cz_i \in \R^3$ and the features $\ch_i \in \R^{c}$.
The full feature matrix is thus $\cX = \cZ \parallel \cH$.
The initial features are computed from the positions and the monitor $m_i$ by two
encoders, as in \citet{rowbottom_adaptive2025}, in turn taken from UM2N \citep{zhang2024towards}, which give
every node a summary of its surroundings before the diffusing layers.
The first encoder sums a learned function of the edges at node $i$, that is, over its neighbours $j \in \mathcal N(i)$, the nodes that share an edge with $i$,
\begin{align*}
    \boldsymbol\xi_i = \sum_{j \in \mathcal N(i)} F\big(\cz_j - \cz_i,\ |\cz_j - \cz_i|,\ m_i,\ m_j\big) \in \R^{16},
\end{align*}
where $F: \R^6 \to \R^{16}$ is a small MLP.
The second encoder computes $\boldsymbol\eta_i \in \R^{16}$ with a transformer in which each node attends only to the nodes in the same cube of a grid of side $s = h\sqrt{32\sqrt3} \approx 7.44\,h$, with $h$ the mean edge length, and then to the nodes in the same cube of the grid shifted by $s/2$. Restricting attention to cubes keeps the cost linear in the number of nodes.
The initial features are $\ch^0_i = \sigma\big(W_0(\cz_i, m_i, \boldsymbol\xi_i, \boldsymbol\eta_i) + b_0\big)$, with learned $W_0 \in \R^{c\times 36}$ and $b_0 \in \R^c$.

Layer $k = 0, \ldots, L-1$ takes $\cx^k_i = \cz^k_i \parallel \ch^k_i$, the position and features of node $i$
after the previous layer, starting from the starting mesh $\cz^0_i$ and the initial features $\ch^0_i$. 
The output of the network is the mesh $\cZ^L$.

\begin{figure}[ht]
      \vskip 0.2in
      \begin{center}
        \centerline{\includegraphics[width=0.8\columnwidth]{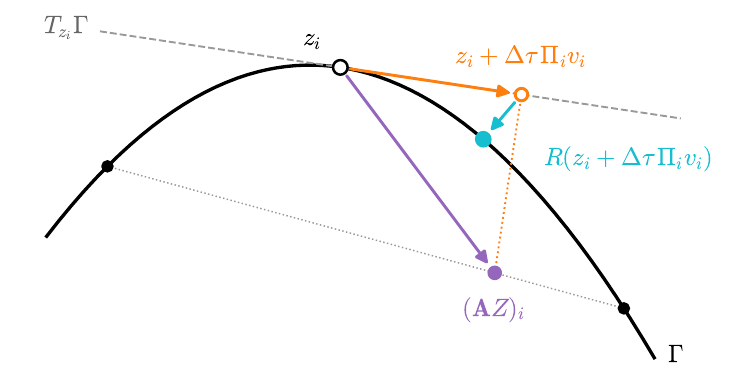}}
        \caption{Illustration of mesh movement procedure. The unprojected velocity is not tangential, and is projected to $T_{\cz_i} \Gamma$. The Euler step leaves the surface, so it is retracted back onto $\Gamma$.}
        \label{fig:retraction}
      \end{center}
      \vskip -0.2in
    \end{figure}

\begin{figure*}[t]
    \centering
    \resizebox{\linewidth}{!}{
    \begin{tikzpicture}[
    node distance=5mm and 7mm, >=Stealth,
    box/.style={draw, rounded corners=2pt, align=center, font=\small, inner sep=4pt, minimum height=11mm},
    net/.style={box, fill=blue!7},
    grad/.style={->, dashed, thick, gray!70!black}]
  \node[box] (mesh) {starting mesh\\$\cZ^0$, nodes on $\Gamma$};
  \node[box, right=of mesh] (solve0) {one FEM solve\\monitor $m$};
  \node[box, right=of solve0] (feat) {features per node:\\position $\cz$,\\monitor $m$};
  \node[net, right=of feat] (enc) {encoders:\\first (neighbours),\\second (attention in\\cube patches)};
  \node[net, right=of enc] (layers) {$L = 4$ layers, each:\\attention on mesh edges,\\then 32 steps of\\move $\to$ project $\to$ retract};
  \node[box, right=of layers] (out) {adapted mesh\\$\cZ^L$, nodes on $\Gamma$};
  \node[box, below=12mm of out] (solve) {FEM solve on $\cZ^L$};
  \node[box, below=12mm of layers] (err) {error on $\Gamma$ (lift):\\$E(\cZ^L)/E(\cZ^0)$ + regularisers};
  \draw[->] (mesh) -- (solve0);
  \draw[->] (solve0) -- (feat);
  \draw[->] (feat) -- (enc);
  \draw[->] (enc) -- (layers);
  \draw[->] (mesh.north) -- ++(0, 4mm) -| node[pos=0.25, above, font=\scriptsize] {positions} (layers.north);
  \draw[->] (layers) -- (out);
  \draw[->] (out) -- (solve);
  \draw[->] (solve) -- (err);
  \draw[grad] (err) -- node[left, font=\scriptsize, align=right]
      {$\partial E/\partial\cZ^L$: Firedrake adjoint\\$\partial \cZ^L/\partial\theta$: unrolled in PyTorch} (layers);
  \node[font=\scriptsize\itshape, gray!70!black, below=1mm of err] {training only};
\end{tikzpicture}}
    \caption{The method. Top row: one pass of the network, from the starting mesh to the adapted mesh. Bottom row and
dashed arrow: used in training only.}
    \label{fig:flowchart}
\end{figure*}
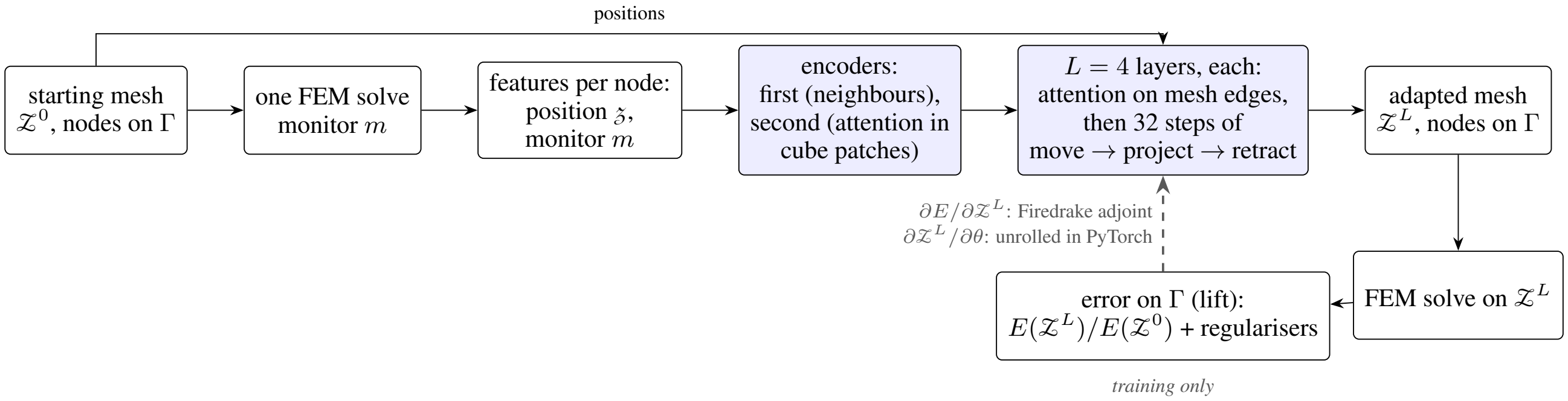

Each layer does the following, for each head $q = 1, \ldots, N_H$.
\begin{enumerate}
    \item Compute, for each node, \[\cy^{k,q}_i = W^{k,q} \cx^{k}_i + b^{k,q},\] where $W^{k,q} \in \R^{c \times (c+3)}$ and $b^{k,q} \in \R^{c}$ are learned. The weight matrix in other words mixes the positions into the features. 
    \item For each head, node $i$ scores each neighbour in its neighbour set $\mathcal N(i)$ and computes the weight 
    \begin{align*}
    e^{k,q}_{ij} = \sigma\left((a_{\mathrm l}^{k,q})^\top \cy^{k,q}_i + (a_{\mathrm r}^{k,q})^{\top} \cy^{k,q}_j\right),
    \end{align*}
    where $a_{\mathrm l}^{k,q} \in \R^{c}$ and $a_{\mathrm r}^{k,q} \in \R^c$ are learnable, $\alpha^{k,q}_{ij} = \exp e^{k,q}_{ij}/\sum_{j'\in\mathcal N(i)} \exp e^{k,q}_{ij'}$ and $\sigma$ is the SELU activation function.
    This is the static attention of \citet{brody2022}, so that each head learns one score per node and nodes are drawn towards their high-scoring neighbours. 
    \item Average the weights over the heads, obtaining for each node \[\bar\alpha^k_{ij} = \frac{1}{N_H} \sum_{q=1}^{N_H} \alpha^{k,q}_{ij}.\]
    All nodes move simultaneously, and to move node $i$ one step, we compute
    \begin{align*}
        \cz_i \leftarrow R\left( \cz_i + \Delta\tau  \Pi_i \sum_{j\in\mathcal N(i)} \bar\alpha^k_{ij}\,(\cz_j - \cz_i) \right).
    \end{align*}
    Here,  $\Pi_i$ is the projection onto the tangent space of $\Gamma$ at $\cz_i$, given by 
    $$
    \Pi_{i} = I-\nu(\cz_i) \otimes \nu(\cz_i),
    $$
    where $\nu(\cz_i)$ is the surface normal of $\Gamma$ at $\cz_i$ given by $\nu = \nabla\phi/|\nabla\phi|$.
    Further, $R$ is the retraction back onto $\Gamma$ given by the Newton iterations
    \begin{align*}
    \cz_i \leftarrow \cz_i - \phi(\cz_i )\frac{\nabla \phi(\cz_i)}{\|\nabla \phi(\cz_i)\|^2}
    \end{align*}
    This runs for at least one iteration and at most 20, but stops when 
    $|\phi(\cz_i)|/\|\nabla \phi(\cz_i)\| < 10^{-12}$ at every node.
    This is not the closest point projection, but returns points to the surface. 
    Differentiation is by unrolling. 
    We illustrate the procedure in \Cref{fig:retraction}. 
    By always taking at least one step, the derivative for a node already on the surface evaluates to the tangential projector, which suppresses potentially normal components of the gradient, preventing optimization steps from drifting off the manifold.
    Each node is moved $N$ steps to obtain $\cz_{i}^{k+1}$. 
    \item Update the features by 
    \begin{align*}
        \ch^{k+1}_i = \sigma\left( \frac{1}{N_H} \sum_{q=1}^{N_H} \sum_{j\in\mathcal N(i)} \alpha^{k,q}_{ij}\, \cy^{k,q}_j \right).
    \end{align*}
    Thus, each node's new features are given by the activation of an attention-weighted average of its neighbours' transformed features, averaged over the heads. 
\end{enumerate}
We stack $L$ such layers. Attention is re-computed at the start of each layer and then held fixed until the next layer.  
    Note that our mesh mover belongs to the attention-weighted graph-diffusion deformers of \citet{rowbottom_adaptive2025}, trained on the FEM error through the adjoint.
    On a surface, two things change: the velocity is projected onto the tangent plane, and nodes are retracted onto $\Gamma$ after every step. The error is measured on $\Gamma$ through the lift, and a closed surface needs a quality term because diffusion with no boundary collapses the mesh, as we explain in the following section.
We illustrate the method in \Cref{fig:flowchart}.

    Further, it is possible to give some guarantees that the mesh mover produces good meshes, in the sense that it under certain assumptions does not tangle the mesh provided that the step size is small enough and that the mesh in the previous step is sufficiently good. 
Consider a cell $K$ with nodes $a, b, c \in \Gamma$ and its signed area
\begin{align}
    \label{eq:sign_orient}
    o_K = [(b-a)\times (c-a)] \cdot \nu(c),
\end{align}
where $\nu(c)$ is the normal of $\Gamma$ at $c$. The cell is inverted if $o_K \le 0$.
\begin{theorem}
    \label{th:non_tangle}
    Assume that on a neighbourhood $U$ of $\Gamma$ there are constants $g$ and $M$ such that $|\nabla\phi(x)| \ge g > 0$ and $\|\nabla^2\phi(x)\|_2 \le M$ for all $x \in U$, with $\|\cdot\|_2$ the spectral norm, and set $\kappa = M/g$.
    Let $L_i = \max_{j \in \mathcal{N}(i)} |\cz_j-\cz_i|$ be the longest edge at node $i$, $e_1 = |b-a|$, $e_2 = |c-a|$ and $\delta_K = \Delta\tau \max_{i \in \{a,b,c\}} L_i(1+\kappa L_i\Delta\tau)$.
    Assume that $\kappa L_i\Delta\tau \le 1$ for $i \in \{a,b,c\}$ and that $U$ contains every point within distance $\delta_K$ of $\Gamma$.
    If
    \begin{align*}
        o_K > 2\delta_K (e_1+e_2) {+} 4\delta_K^2 + \kappa \delta_K(e_1+2\delta_K)(e_2+2\delta_K),
    \end{align*}
    then for any attention weights $\bar\alpha_{ij} \ge 0$ with $\sum_j \bar\alpha_{ij} = 1$, the cell after one diffusion step, with nodes $a', b', c'$, has $o_K' = [(b'-a')\times(c'-a')]\cdot\nu(c') > 0$.
\end{theorem}
The proof is in \Cref{app:proof}.
The quantities in \Cref{th:non_tangle} have direct interpretations. $\kappa$ bounds how fast the normal $\nu$ turns in $U$, and is therefore a bound on the principal curvature of $\Gamma$.
$L_i$ is the longest edge at node $i$, so one diffusion step moves node $i$ at most $L_i\Delta\tau$ along the tangent plane, and the retraction adds at most $\kappa(L_i\Delta\tau)^2$.
Hence, $\delta_K$ bounds how far any corner of $K$ moves in one step. 
The condition on $o_K$ then says that the signed area of $K$ exceeds the largest change one step can make to it: the first two terms bound the change from moving the corners, and the last the change from the normal turning by up to $\kappa\delta_K$, i.e. in essence is mild regularity assumption on the initial mesh.

\subsection{Features, setup, and training}

Each node is given its position $\cz_i$ and the value of the monitor
\begin{align*}
  m_i = \|H(\cz_i)\|_F \,/\, \max_j \|H(\cz_j)\|_F
\end{align*}
at that node of the starting mesh, where $H$ is the Hessian of the FEM solution on the starting mesh,
recovered as in \citet{rowbottom_adaptive2025}. 
Note that the network is not explicitly informed about $\Gamma$, it only sees the positions. The surface $\Gamma$ enters only through the retraction and projection. 

To train the network, we select $P$ training problems (which may be on different surfaces). The network $\mathcal N_\theta$, with parameters $\theta$ and $L$ layers, maps the starting mesh $\cZ^0_p$ and the data of problem $p$ to $\cZ^L_p$.
We consider the loss
\begin{align*}
    \mathcal{L} = \frac{1}{P}\sum_{p=1}^{P} \left( \frac{E_p(\mathcal Z^L_p)}{E_p(\mathcal Z^0_p)} + w_{\mathrm{eq}}\,Q_{\mathrm{eq}} + w_{\mathrm{bar}}\,Q_{\mathrm{bar}} \right), 
\end{align*}
where $E_p(\cZ) = \|U_h(\cZ)^\ell-u_p\|_{L^2(\Gamma)}^2$ with $u_p$ being the exact solution to problem $p$ evaluated on the true surface, and  $Q_{\mathrm{eq}}$ and $Q_{\mathrm{bar}}$ are regularisers with weights $w_{\mathrm{eq}}, w_{\mathrm{bar}}>0$. 
In more detail, the first regulariser is an \emph{equidistribution term} that penalises highly localised clustering of cells. 
To compute it, we consider first the mesh density. 
At node $i$ it is $\rho_i = 1 + \alpha m_i$ 
for some $\alpha > 0$.
Note that $\rho_i$ is computed once on the starting mesh and stays with node $i$ as it moves.
Then, for a cell $K$ with nodes $a,b,c$, we compute the load $I_K = |K|\frac{\rho_a + \rho_b + \rho_c}{3}$, where $|K|$ is the area of $K$.
The term is given by 
\begin{align*}
    Q_{\mathrm{eq}} = \sum_K \left(I_K/\bar{I} - 1\right)^2,
\end{align*}
where $ \bar I$ is the mean of $I_K$ over all cells.
Note that if the loads are equally distributed among the cells, then the term is zero. 
If we did not divide by the mean load, a mesh collapsing towards a point would have all loads going to zero, so the undivided term would be zero, and a collapsed mesh would score best. 

The second regulariser is a barrier term, which is included to keep cells away from flipping. To construct it, recall the signed area \eqref{eq:sign_orient}. Let $o_K^0$ be its value on the starting mesh, so that $o_K/o_K^0$ tracks flips of the cell.
The regulariser is now given by 
\begin{align*}
Q_{\mathrm{bar}} = \sum_K \max\!\left(0,\ \varepsilon - \frac{o_K}{o_K^0}\right)^2,
\end{align*}
where $\varepsilon > 0$ is a small number. 

The gradient of the loss is computed via 
\begin{align*}
    \frac{d\mathcal L}{d\theta} = \frac{\partial \mathcal L}{\partial \mathcal Z^L}\,\frac{d\mathcal Z^L}{d\theta},
\end{align*}
where the first factor contains the derivative of the FEM error with respect to the node coordinates. This is in turn computed via Firedrake's adjoint \cite{ham2019automated,Mitusch2019}, following \citet{rowbottom_adaptive2025}.
The second factor comes directly from PyTorch by unrolling every operation of the network. 

For training, we use $6$ bumpy genus $0$ surfaces, deformed by a rotated spherical harmonic function. See Appendix \ref{sec:app:details:compute_mesh} for details on the generation of the training surfaces and the construction of meshes on them.

\subsection{Time-dependent problems}\label{sec:time_dep}
The network is only trained on elliptic problems, which do not depend on time.
Nevertheless, it can be used unchanged on time-dependent problems.
At each time step $t_n$, the monitor $m^n$ of the current FEM solution $U_h^n$ on $\cZ^n$ is interpolated onto the starting mesh $\cZ^0$. 
We denote the interpolated monitor by $I_0 m^n$.  
The interpolated monitor is fed into the network to deform the initial mesh, via $\cZ^{n+1} = \mathcal{N}_\theta(\cZ^0,I_0 m^n)$.
The solution itself is never interpolated between meshes. Following the arbitrary Lagrangian--Eulerian (ALE)
approach \citep{Elliott2012_ale, Elliott2014}, each node keeps its value as it moves, and the motion enters through
the mesh velocity $w_h = \sum_j \dot\cz_j\psi_j$. This gives
\begin{align*}
    M\dot U - WU + AU = F,
\end{align*}
with $M$, $A$ and $F$ the usual mass matrix, stiffness matrix and load vector on the current mesh $\Gamma_h(t)$ and
$W_{ij} = (w_h\cdot\nabla_{\Gamma_h}\psi_j, \psi_i)_{L^2(\Gamma_h(t))}$, the non-conservative ALE form of
\citet{formaggia1999stability}.
We step in time with BDF2, with all matrices assembled on the new mesh. 
A second-order scheme, rather than for instance Euler, is used as the network may move nodes over steep parts of the solution. 
On an evolving surface $\Gamma(t)$ with velocity $v$, $w_h$ is replaced by $w_h - v_h$ in $W$, where $v_h$ is the approximation of the surface velocity, and the term $u\nabla_\Gamma\cdot v$, which accounts for the stretching of the surface, adds a mass-type matrix to the discrete system.
See \Cref{sec:app_time_dep} for more details.

\section{Experiments}

\subsection{Experimental details}

For each problem, we solve it once on the starting mesh, compute the monitor, and let the network deform the mesh. We then perform a FEM solve on the moved mesh, and compare its error with the error of the FEM solve on the starting mesh. 

\textbf{Surfaces and meshes.} Apart from the surfaces used in training, we generate new surfaces and meshes unseen in training, namely, the unit sphere, the ellipsoid with semiaxes $1,3/2$, and $2$, two unseen bumpy genus $0$ surfaces and two tori, both with major radius $R =1$ and minor radii $r = 0.40$ and $r = 0.65$.
The generation of the bumpy genus $0$ surfaces and the starting meshes is described in Appendix \ref{sec:app:details:compute_mesh}.
The starting meshes have 642 nodes on the genus 0 surfaces, and 1056 and 1728 on the two tori.

\textbf{Training data.} Consider the function
\begin{align*}
u(x) = \sum_{k=1}^{2} a_k \exp\left(-\frac{|x - c_k|^2}{\sigma_k^2}\right), 
\end{align*}
where the centres $c_k$ are chosen randomly on $\Gamma$ and each $\sigma_k$ is chosen uniformly randomly in $[0.25,0.5]$ for the genus $0$ surfaces and $[0.15,0.35]$ for the tori.
The amplitudes are uniform in $[0.5,1.5]$. 
While the strong form of the PDE suggests computing $f = -\Delta_\Gamma u + u$, so that $u$ is the exact solution to the Helmholtz equation with $f$ as right-hand side, we never compute $f$ itself, which would need second derivatives of $u$ and the curvature of $\Gamma$. 
Instead, we consider the problems only in their weak form,
\begin{align*}
    (\nabla_{\Gamma } u, \nabla_{\Gamma}v)_{L^2(\Gamma)} + ( u,v)_{L^2(\Gamma)} = (f,v)_{L^2(\Gamma)},
\end{align*}
and the tangential gradient is the tangential projection of the standard $\R^3$-gradient, so $(f,v)_{L^2(\Gamma)}$ is the left-hand side evaluated at the known $u$, which needs only first derivatives of $u$.
We include the constant term in the operator to ensure existence of unique solutions. 

We generate 24 training problems (4 on each of the 6 training surfaces), 12 validation problems (2 on each training surface) and 48 test problems (4 on each of the 12 test surfaces: the 6 training surfaces and the 6 new ones).

\looseness=-1
Training and all test runs were done on Isambard-AI  \citep{isambard_cite}, and every time reported was measured on one core of an Apple M5 laptop, without a GPU.

\textbf{Evaluation.} For one problem the loss is the squared $L^2$ error on the moved mesh divided by the squared $L^2$ error on the uniform starting mesh, plus $w_{\mathrm{eq}}Q_{\mathrm{eq}} + w_{\mathrm{bar}}Q_{\mathrm{bar}}$, with $w_{\mathrm{eq}} = 10^{-3}$, $w_{\mathrm{bar}} = 0.1$, $\alpha = 5$ and $\varepsilon = 0.2$.
Each optimiser step uses one problem.
With probability $1/2$ the network starts not from the uniform starting mesh but from one of three graded meshes of the same surface, each concentrated around a random point unrelated to the problem, so that it also learns to repair a poor mesh.
We use Adam with learning rate $10^{-3}$ and gradient norms clipped at 1, for 100 epochs.
The network size and the number of epochs were chosen on the validation problems by rules fixed before running them, and every setting was fixed before any test run.

We consider three baselines available to us for all surfaces. 
First, we consider a control network, which is trained in the same way with the monitor set to 1, so it cannot see the solution and can only repair the mesh. 
Second, we include direct optimization, where we run $500$ Adam steps on the node positions with a learning rate of $3\times 10^{-3}$ on the training loss. 
This is done for each problem separately. It uses the solution to optimize, which the network does not. This is therefore not a practical method for $r$-adaptivity, but rather something that indicates a possible ceiling. 
Third, we use Huang's method, that is, we minimise the variational meshing functional of \citet{Huang2001}, discretized as in \citet{Huang2015} with $\theta = 1/3$ and $p = 3/2$, with density $\rho = 1 + \alpha m$ from the same monitor $m$ as the network and $\alpha = 5$ fixed before any test run (details in \Cref{sec:app_classics}). 

We evaluate the outcomes in two ways. First, we compute the $L^2$ error reduction against the starting mesh at equal node count.
For one training seed and a group of test problems, we average over the problems the ratio of the squared $L^2$ error on the moved mesh to that on the starting mesh. The reduction is one minus the square root of this average, in percent. We report its mean over the 10 seeds and the 95\% Student-$t$ interval of that mean.
Further, we also compute the worst cell quality, which is given by the smallest value, over all cells and runs, of $Q_K = 4\sqrt3\,|K|/(\ell_1^2 + \ell_2^2 + \ell_3^2)$, with $\ell_1, \ell_2, \ell_3$ the edge lengths of $K$. It is 1 for an equilateral triangle and tends to 0 as the triangle degenerates.

\subsection{The Helmholtz equation}
We here consider the performance on the test set, i.e., the network applied directly to the problems of the same type as in the training data. 
The results are in \Cref{tab:helmholtz}. 
We measure the error against the exact solution.
We note in particular that we achieve lower errors, even on surfaces the network never saw. In particular, on the unseen genus $0$ surface, we see an error improvement of $42.2\% $ and on the tori, $58.5\%$. 
The control network, on the other hand, achieves no such gains, meaning that the improvement is not simply due to mesh repair. 
Moreover, we achieve between $75\%$ and $89\%$ of what direct optimization gains, in $0.21$ seconds instead of $40$ seconds, with higher cell quality. 
Huang's method lowers the error between $14\%$ and $17\%$ at $\alpha = 5$, takes $1.7$ seconds per mesh and the worst cell quality is $0.8$.

\begin{table*}[t]
\caption{The Helmholtz equation $-\Delta_\Gamma u + u = f$, test problems at 642 nodes (tori 1056 and 1728). Error reduction against the starting mesh at equal node count, \% (higher is better), mean $\pm$ 95\% interval over 10 training seeds, no GPU is used at inference.  No run has a flipped cell. $^\dagger$Uses the exact solution, a reference, not a practical method. Huang's functional: the variational meshing functional of Huang \citep{Huang2001} with the same monitor and $\alpha = 5$, fixed in advance. Deterministic, so no interval.}
\label{tab:helmholtz}
\centering
\small
\begin{tabular}{lcccccc}
\toprule
Method & Seen $\uparrow$ & Sphere, ellipsoid $\uparrow$ & Unseen gen. 0 $\uparrow$ & Unseen gen. 1 $\uparrow$ & Time (s) $\downarrow$ & Worst qual. $\uparrow$ \\
\midrule
Direct$^\dagger$ & 60.9 & 59.3 & 56.4 & 65.9 & 40 & 0.05 \\
Huang's, $\alpha = 5$ & 16.5 & 16.5 & 15.8 & 13.6 & 1.7 & 0.80 \\
Control network & $-$3.9 $\pm$ 1.7 & $-$2.8 $\pm$ 1.9 & $-$3.7 $\pm$ 1.3 & 1.1 $\pm$ 4.3 & 0.21 & 0.71 \\
\rowcolor[gray]{0.92}Ours & 47.8 $\pm$ 0.7 & 46.9 $\pm$ 0.7 & 42.2 $\pm$ 0.9 & 58.5 $\pm$ 0.6 & 0.21 & 0.37 \\
\bottomrule
\end{tabular}
\end{table*}

\begin{figure*}[t]
  \centering
  \subfigure[The starting mesh, 642 nodes, coloured by its FEM solution]{\includegraphics[width=0.31\textwidth]{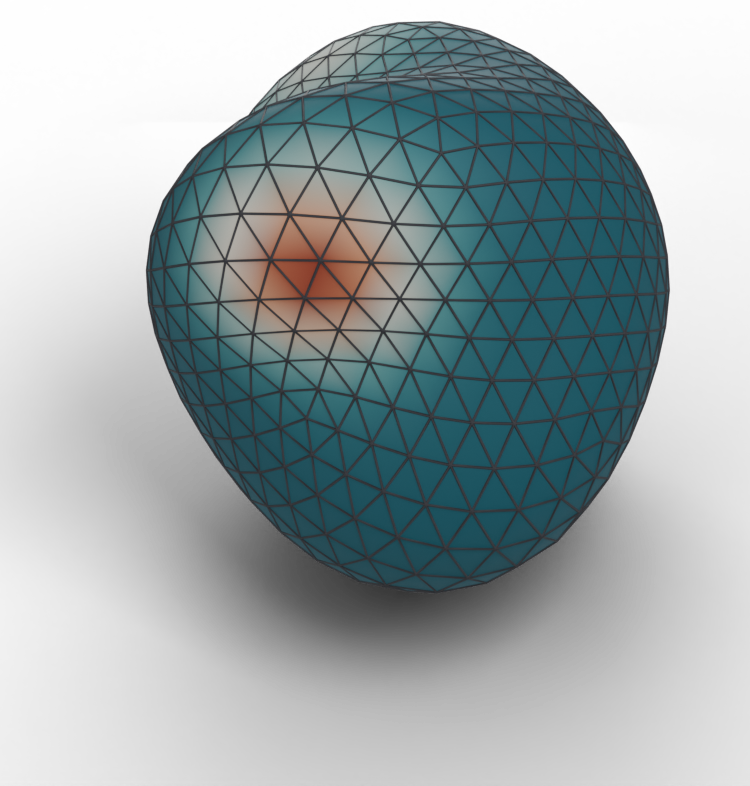}}\hfill
  \subfigure[One pass 40.6\% with worst quality 0.65.]{\includegraphics[width=0.31\textwidth]{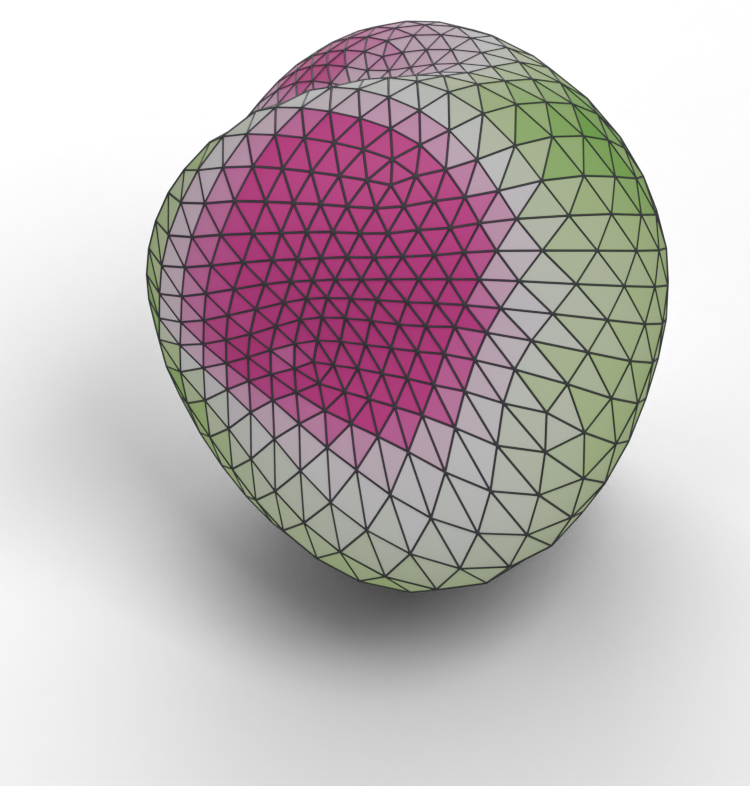}}\hfill
  \subfigure[Direct optimisation 59.1\% with worst quality 0.09]{\includegraphics[width=0.31\textwidth]{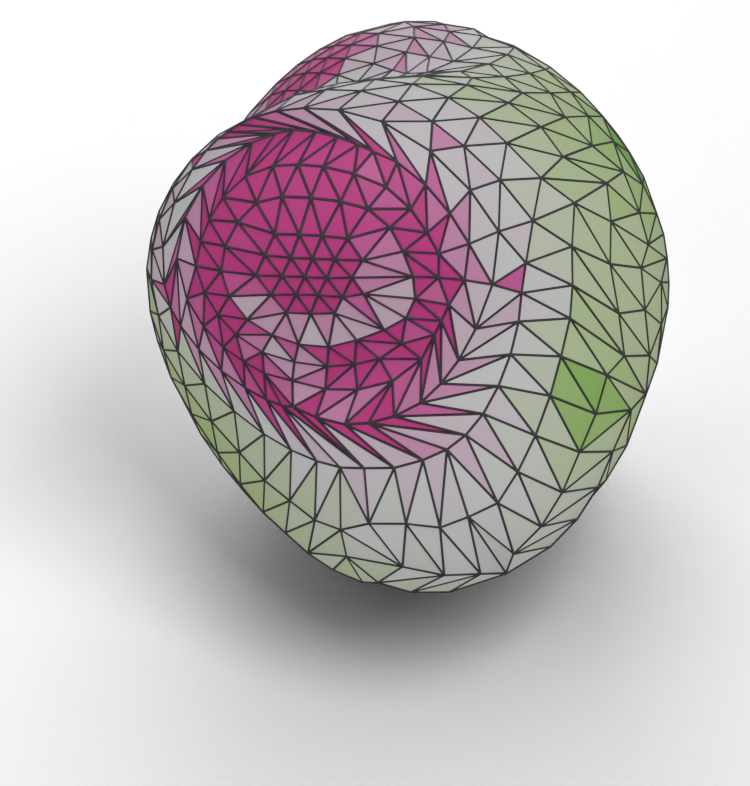}}
  \\[-2pt]
  \begin{minipage}{0.33\textwidth}\centering\includegraphics[width=0.72\textwidth]{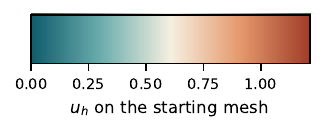}\end{minipage}%
  \begin{minipage}{0.65\textwidth}\centering\includegraphics[width=0.36\textwidth]{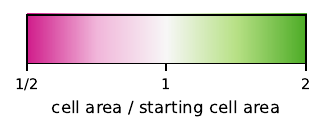}\end{minipage}
  \caption{A Helmholtz test problem, $-\Delta_\Gamma u + u = f$ with $u$ two Gaussian bumps, on a surface the network never saw. Cells coloured by their area relative to the starting mesh (magenta smaller, green larger). One pass of the network lowers the $L^2$ error by 40.6\%, with worst cell quality 0.65. Direct optimisation of this problem reaches 59.1\%, with worst cell quality 0.09.}
  \label{fig:helmholtz}
\end{figure*}

We illustrate the results for one seed in \Cref{fig:helmholtz}.
This run was chosen as it is median-performing result on this particular seed.

\subsection{The landscape problem}
We now consider the problem behind \Cref{fig:teaser}, $-\Delta_\Gamma u + V u = 1$, where $V$ is a spatially varying potential. 
This problem is known as the landscape problem \citep{Filoche2012}.
The solution $u$ has significantly different behaviour from the Gaussian bumps used in training. 
Indeed, $u$ has irregular structure over the whole domain, whereas the training data are two smooth bumps. 
There is no closed-form solution available, so instead we compare against a reference approximation computed on a mesh with 163842 nodes for the genus $0$ surface, and between $272623$ and $442368$ nodes for the tori. 
We choose $V(x) = \frac{\sum_k v_k \exp\left(-|x - p_k|^2/\zeta^2\right)}{\sum_k \exp\left(-|x - p_k|^2/\zeta^2\right)}$ where $p_k$ are random points on $\Gamma$ and $v_k$ are chosen randomly. We consider two cases. 
The first is $80$ points where $v_k$ randomly is either $0$ or $400$ with equal probability, and $\zeta = 0.08$.
The second is $300$ points where each $v_k$ is uniform in $[0,400]$ and $\zeta = 0.05$.
On the six surfaces not in the training set, we generate $4$ potentials, two of each kind. 
We summarize the results in \Cref{tab:landscapes}. 
In particular, we see that the gains grow as the mesh resolution increases. 
We speculate that this is due to the coarse meshes being unable to resolve the features present in the rough potentials so that there is more to gain when there are more nodes to move.

\begin{table*}[t]
\caption{The landscape problem results. Error reduction, \%, mean $\pm$ 95\% interval over 10 seeds. We compare with the control network, that does not see the monitor.}
\label{tab:landscapes}
\centering
\small
\begin{tabular}{llccc}
\toprule
Nodes (tori) & Network & Sphere, ellipsoid $\uparrow$ & Unseen genus 0 $\uparrow$ & Unseen genus 1 $\uparrow$ \\
\midrule
\rowcolor[gray]{0.92}642 (1056--1728) & Ours & 8.4 $\pm$ 1.4 & 4.7 $\pm$ 1.2 & 16.7 $\pm$ 0.9 \\
 & Control & $-$4.4 $\pm$ 1.1 & $-$3.4 $\pm$ 0.9 & 0.5 $\pm$ 1.6 \\
\addlinespace
\rowcolor[gray]{0.92}2562 (4224--6912) & Ours & 17.4 $\pm$ 1.0 & 14.0 $\pm$ 0.9 & 26.2 $\pm$ 0.9 \\
 & Control & $-$2.2 $\pm$ 0.8 & $-$1.2 $\pm$ 0.5 & 4.4 $\pm$ 1.6 \\
\addlinespace
\rowcolor[gray]{0.92}10242 (17095--27648) & Ours & 23.4 $\pm$ 1.4 & 17.3 $\pm$ 1.5 & 30.4 $\pm$ 1.1 \\
 & Control & $-$0.7 $\pm$ 0.2 & $-$0.5 $\pm$ 0.2 & 6.5 $\pm$ 0.8 \\
\bottomrule
\end{tabular}
\end{table*}

\subsection{Benchmarking against classical methods}
We compare with the Monge--Ampère method of \citet{McRae2018}\footnote{We use the code provided in the paper's supplementary information, adapted to modern Firedrake syntax.}. 
As their method is geometry-specific and applies only on the sphere, we can only make the comparison on this surface. For a fair comparison, the method is given the same monitor as our method. The Monge--Amp\`ere step is solved to its default tolerance. 
This takes 2.7, 8.4 and 36.5 seconds at 642, 2562 and 10242 nodes. 
As a comparison, one network pass at the same mesh sizes takes between 0.14 and 1.45 seconds.
Measured in FEM solves on the same mesh, Monge--Ampère costs between $94$ and $135$ FEM solves, whereas our method costs between $5.0$ and $5.3$. 
Monge–Ampère reaches a larger error reduction on the sphere, at 19 to 25 times the cost, and applies to no other surface tested. 
We summarize the results in \Cref{tab:monge_ampere}.

Huang's method applies on every surface.
With $\alpha = 5$, fixed in advance, it lowers the error by 13.6 to 16.5\% at 642 nodes across the four groups of test surfaces, at a mean cost of 52 FEM solves per mesh, against 42.2 to 58.5\% for one network pass at 6.5 solves.
A larger $\alpha$ gains more at a higher cost: at $\alpha = 100$, 36.5 to 43.3\% at 143 solves. 

\begin{table*}[t]
\caption{Monge--Amp\`ere mesh relocation \citep{McRae2018} on the sphere, the one surface where it applies, versus one network pass. Both get the same monitor, from the FEM solution on the starting mesh. Error reduction against the starting mesh, \% (ours: mean $\pm$ 95\% interval over 10 seeds). Cost of moving the mesh in units of one FEM solve on the same mesh.}
\label{tab:monge_ampere}
\centering
\small
\begin{tabular}{l c >{\columncolor[gray]{0.92}}c c >{\columncolor[gray]{0.92}}c}
\toprule
Problem (nodes) & \multicolumn{2}{c}{Error reduction (\%) $\uparrow$} & \multicolumn{2}{c}{Cost (FEM solves) $\downarrow$} \\
 & M--A & Ours & M--A & Ours \\
\midrule
Helmholtz (642) & \textbf{43.0} & 39.9 $\pm$ 0.8 & 94 & \textbf{5.0} \\
Landscape (642) & \textbf{14.7} & 7.7 $\pm$ 1.2 & 101 & \textbf{5.0} \\
Landscape (2562) & \textbf{23.5} & 15.4 $\pm$ 0.6 & 109 & \textbf{5.1} \\
Landscape (10242) & \textbf{33.4} & 19.6 $\pm$ 2.2 & 135 & \textbf{5.3} \\
\bottomrule
\end{tabular}
\end{table*}

\subsection{Mesh relocation on a surface given only as a mesh}
\begin{figure*}[t]
  \centering
  \subfigure[The potential $V$.]{\includegraphics[width=0.235\textwidth]{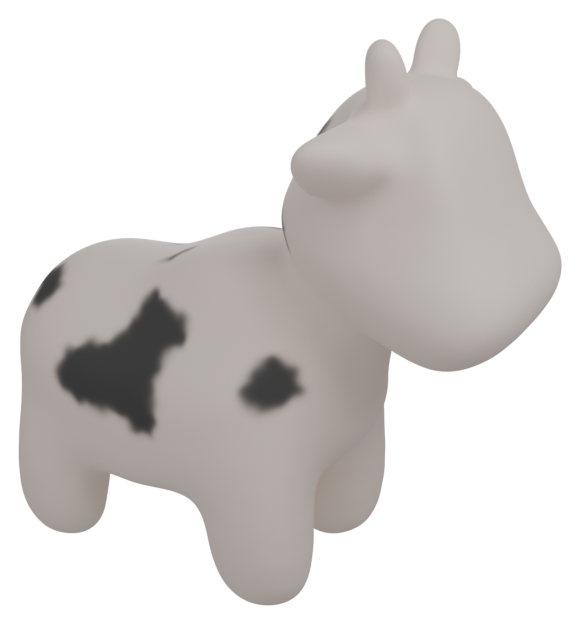}}\hfill
  \subfigure[The solution $u$.]{\includegraphics[width=0.235\textwidth]{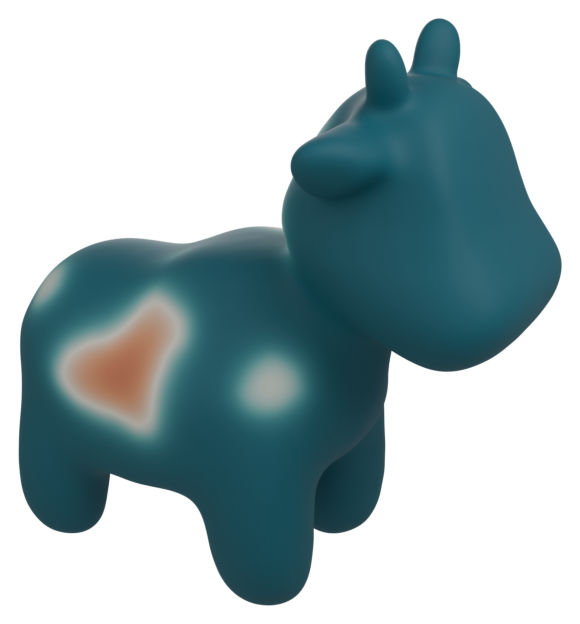}}\hfill
  \subfigure[The starting mesh.]{\includegraphics[width=0.235\textwidth]{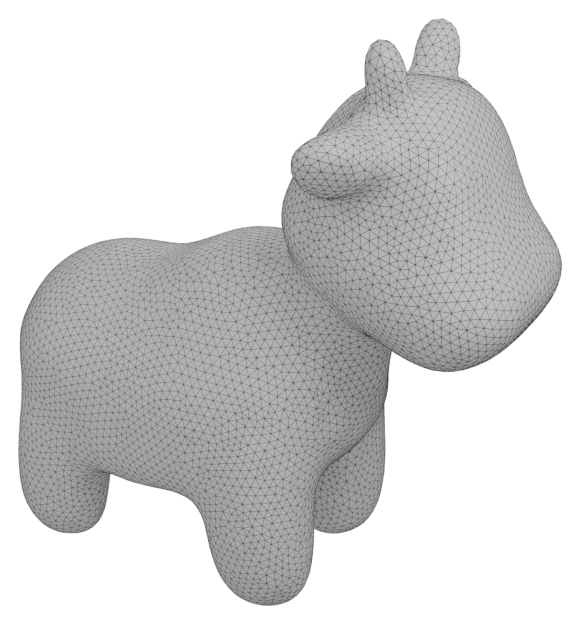}}\hfill
  \subfigure[After one pass.]{\includegraphics[width=0.235\textwidth]{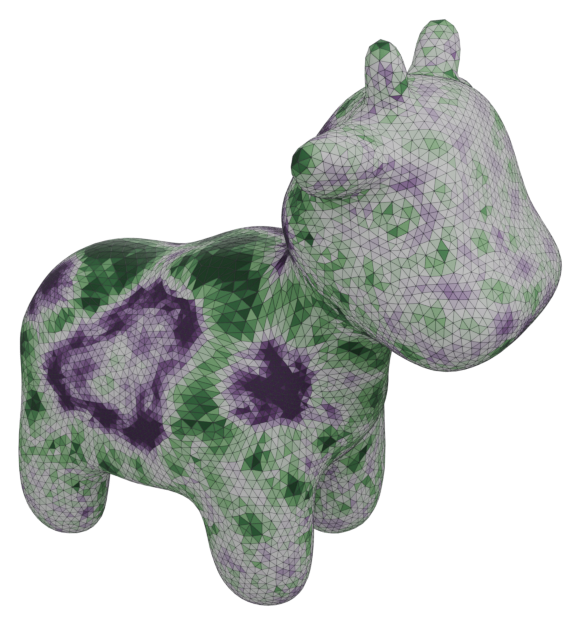}}
  \\[-2pt]
  \begin{minipage}{0.235\textwidth}\centering\includegraphics[width=\linewidth]{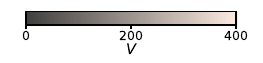}\end{minipage}\hfill
  \begin{minipage}{0.235\textwidth}\centering\includegraphics[width=\linewidth]{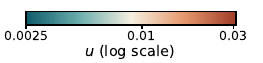}\end{minipage}\hfill
  \begin{minipage}{0.235\textwidth}\mbox{}\end{minipage}\hfill
  \begin{minipage}{0.235\textwidth}\centering\includegraphics[width=\linewidth]{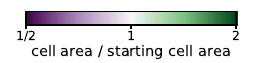}\end{minipage}
   \caption{The landscape problem $-\Delta_\Gamma u + Vu = 1$ on Spot \citep{crane2013robust}, a surface given only as a triangle mesh. $\Gamma$ is the zero level set of a neural implicit representation fitted to it. (a) The potential is Spot's coat: $V = 0$ on the dark patches and $400$ elsewhere. (b) The reference solution. (c) The uniform starting mesh, 10203 nodes. (d) The mesh after one pass of the network with cells coloured by their area relative to the starting mesh (purple smaller, green larger). The network makes the cells smaller along the edges of the patches, and the $L^2$ error falls by 29.9\%.}
  \label{fig:spot}
  \end{figure*}

The method needs a level set function. In many settings, we are not provided with it but rather only some initial mesh of it. 
However, in this setting, it is possible to learn the level set function. 
We consider the mesh of Spot the cow \citep{crane2013robust}.
We fit a SIREN network with 4 hidden layers of width 256 \citep{sitzmann2020implicit} to the mesh, obtaining a learned level set function $\phi_\theta$. 
Then we use Gmsh \citep{Geuzaine2009} to build a new mesh of Spot's surface with a uniform edge length, and retract its nodes onto $\{\phi_\theta = 0\}$. 
The new mesh has 10203 nodes.
We use a mesh built in the same way with $143474$ nodes to compute reference solutions. 
We consider the Landscape problem on Spot, and use Spot's coat to construct $V(x)$. It is $0$ at the patches, and $400$ outside.
The error falls by  27.5 ± 2.0\% ( mean and $95\%$ confidence intervals over 10 seeds, range 23.2 to 30.9\%).
The control network gives 0.4 ± 1.8.
No cell flips and the worst cell quality is 0.37. 
This is in the range of \Cref{tab:landscapes} at 10242 nodes.
The potential, the solution, the starting mesh and the network's mesh are plotted in \Cref{fig:spot}.
Cells are coloured by their area relative to the starting mesh.
Adjusting for the cost of evaluating the neural network representation of the surface, the performance is the same as for the explicit surfaces. 
A fast neural representation is thus crucial for performance. 

\subsection{The travelling bump}
We consider the travelling bump problem, i.e., the equation 
\begin{align*}
    \partial_t u - \Delta_\Gamma u + u = f,
\end{align*}
where $u$ is a Gaussian bump of width $\sigma = 0.25$ moving at unit speed along a path on $\Gamma$ for half a lap. 
We compute $f$ from $u$ so that the solution is known exactly.
We apply the ALE-based methodology described in \Cref{sec:time_dep}. The network is the one of Table~\ref{tab:helmholtz}. 
We use BDF2 method to discretize in time, with a time step of $0.02$ and run for $157$ steps. 
We use $642$ nodes for the genus $0$ surfaces and $1056$ for the tori, as in \Cref{tab:helmholtz}, and the score is the reduction of $L^2$ error over time, $\big(\sum_n\|e_n\|^2\big)^{1/2}$, where $e_n$ is the error at time $n$, compared with the fixed starting mesh. 
The results, over $5$ seeds, are reported in \Cref{tab:bump}. 
\begin{table}[t]
\caption{Results for the travelling bump, $u_t - \Delta_\Gamma u + u = f$ with $u$ a Gaussian bump moving along a path on $\Gamma$ for half a lap.}
\label{tab:bump}
\centering
\small
\begin{tabular}{lcc}
\toprule
Surface & Reduction (\%) $\uparrow$ & Worst quality $\uparrow$ \\
\midrule
Seen & 60.4 $\pm$ 1.4 & 0.45 \\
Unseen genus 0  & 58.8 $\pm$ 2.1 & 0.52 \\
Unseen genus 1 & 56.6 $\pm$ 1.9 & 0.40 \\
\bottomrule
\end{tabular}
\end{table}
\subsection{Excitable waves}

We consider Barkley's model of a wave propagating through an excitable medium, which subsequently relaxes to its resting state once the wave passes. 
It has found use in cardiac electrophysiology and the modelling of oscillating chemical reactions. 
It is a system of equations, containing two scalar functions, the excitation $u$ which spikes rapidly and carries the wave, and the recovery $v$, which grows more slowly and ends the excitation once it is large enough \citep{Barkley1991}. 
The equations are given by 
\begin{align*}
    &\partial_t u = D\Delta_\Gamma u + \mu^{-1}u(1 - u) \left(u - (v + b)/a\right),\\
    &\partial_t v =   \gamma(u - v),
\end{align*}
with $a = 0.75$, $b = 0.02$, $\mu = 0.02$, $D = 0.15$, $\gamma = 2$.
At $t = 0$, we set $v = 0$ and $u(x) = \frac12\big(1 - \tanh((r - 0.2)/0.03)\big)$ with $r = |x-x_0|$ where $x_0$ is a fixed point on $\Gamma$.

The stimulus starts a ring-formed wave, which crosses the surface and dies out on the far side. 
The wave front is narrower than the edges of the starting mesh, so mesh relocation should contract nodes as the wave front passes, and enlarge the cells as the wave has moved past. 

\begin{figure*}[t]
    \centering
    \includegraphics[width=\linewidth]{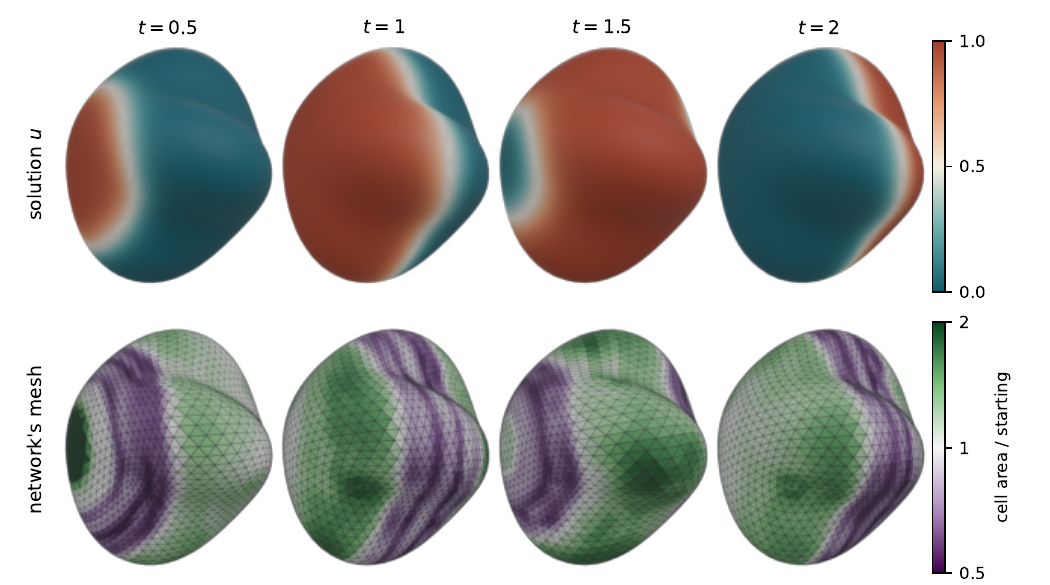}
    \caption{The travelling pulse on a genus $0$ bumpy surface. As the wave front moves across the surface, the network contracts nodes to follow it. Top row shows solution at $t = 0.5, 1, 1.5$ and $2$. Bottom row shows the corresponding mesh.}
    \label{fig:electric}
\end{figure*}

We consider the bumpy genus $0$ surface of \Cref{fig:helmholtz} discretized with $2562$ nodes. 
We use the time-dependent methodology of \Cref{sec:time_dep}, with a step size of $0.0025$. 
We compute the relative $L^2$ error against a reference solution on a mesh with 40962 nodes, with the same step size, and compare with the fixed starting mesh.
We report the error at $t = 0.5, 1, 1.5$ and $2$ time units.
The error falls, on average, by 52, 42, 25 and 31\%. 
No cell flipped, and the worst cell quality is 0.56.
We show a solution in \Cref{fig:electric}.

\subsection{Crawling cell membrane}
We consider a model for cell motility developed by \citet{Elliott2012}, which models a cell membrane as an evolving surface $\Gamma(t)$.
The membrane carries an activator $a_1$ and an inhibitor $a_3$, 
\begin{align*}
   & \partial^\bullet a_i + a_i\nabla_\Gamma\cdot v - D_i\Delta_\Gamma a_i = \gamma f_i, \qquad i = 1, 3,\\
    & \quad f_1 = \frac{(r_1 + s)(a_1^2/a_2 + b_1)}{(s_3 + a_3)(1 + s_1a_1^2)} - r_1a_1,\\
    &\quad f_3 = b_3a_1 - r_3a_3,
\end{align*}
where $a_2$ is the mean of $a_1$ over $\Gamma(t)$, acting as a global inhibitor, and $s$ is a chemotactic signal.
The membrane moves with outward normal speed $V$, where
\begin{align*}
    \omega V = k_p a_1 - k_s H + \lambda,
\end{align*}
$H$ is the mean curvature (the sum of the principal curvatures), and $\lambda$ keeps the enclosed volume fixed.
The activator pushes the membrane out, so the solution moves the surface it lives on.
Here $v = V\nu$ is the velocity of the membrane, $\partial^\bullet a_i$ is the time derivative of $a_i$ following a point of the membrane as it moves with velocity $v$, that is $\partial^\bullet a_i(x(t), t) = \frac{d}{dt}a_i(x(t), t)$ for $\dot x = v$, and the term $a_i\nabla_\Gamma\cdot v$ accounts for the stretching of the membrane: where it stretches, the same amount of chemical covers more area, so the concentration falls.

We write the membrane in spherical coordinates about a point $c$ inside the cell, as the points $c + R(w, t)\,w$ with $w$ on the unit sphere, where $R(\cdot, t)$ is a truncated spherical harmonic series,
\begin{align*}
    R(w, t) = \sum_{l=0}^{16}\sum_{m=-l}^{l}\hat R_{lm}(t)Y_{lm}(w).
\end{align*}
Here, $Y_{lm}$ denotes the real spherical harmonics. 
The membrane is then the zero level set of $\phi(x, t) = |x - c| - R\big((x - c)/|x - c|, t\big)$.
At $t = 0$ it is the unit sphere, $R = 1$.
The coefficients then evolve so that the membrane moves with the outward normal speed $V$ of the force balance: a point moving with velocity $V\nu$ stays on $\{\phi = 0\}$, so $0 = \phi_t + V\nu\cdot\nabla\phi = -R_t + V|\nabla\phi|$, and projecting onto the harmonics gives
\begin{align*}
    \frac{\mathrm{d}}{\mathrm{d}t}\hat R_{lm} = \int_{S^2} V|\nabla\phi| Y_{lm} \mathrm{d} w,
\end{align*}
which we step in time together with the PDE.
The integral is computed with a Gauss–Legendre rule in $\cos\theta$ and the trapezoidal rule in the azimuthal variable.

We take $D_1 = 10$, $D_3 = 70$, $\gamma = 5\cdot10^4$, $r_1 = 0.02$, $r_3 = 0.013$, $s_1 = 10^{-4}$, $s_3 = 0.2$, $b_1 = 0.1$, $b_3 = 5\cdot10^{-3}$, $\omega = 1$, $k_s = 25$, $k_p = 2$, and $s = r_1\rho(1 + e\cdot d(t))/2$ with $\rho = 0.5$, $e$ the unit vector from the centre of the cell to $x$, and $d(t)$ a direction that turns once about the $z$-axis by $t = 0.1$.
Unlike \citet{Elliott2012}, the signal is deterministic, where they add noise. Our $k_p$ is four times their value, so that the cell visibly changes shape, and we start from a formed activator spot.

The mesh has $2562$ nodes. 
We use a time step of $\Delta t = 10^{-4}$, going up to $t =0.1$.
As the surface evolves, we cannot compare against a fixed mesh.
Instead, we construct a radial mesh by placing, at every step, the nodes of the starting mesh on the new membrane, each in its original direction $w_j$ from $c$, that is at $c + R(w_j, t) w_j$.
We call this the radial mesh. 
Each step first moves the membrane by one step of the equation for $\hat R_{lm}$, with $a_1$ from the previous step.
Then, the network moves the radial mesh on the new membrane and $a_1$ and $a_3$ take one step of the scheme of \Cref{sec:time_dep}.

\begin{figure*}[t]
    \centering
    \includegraphics[width=\linewidth]{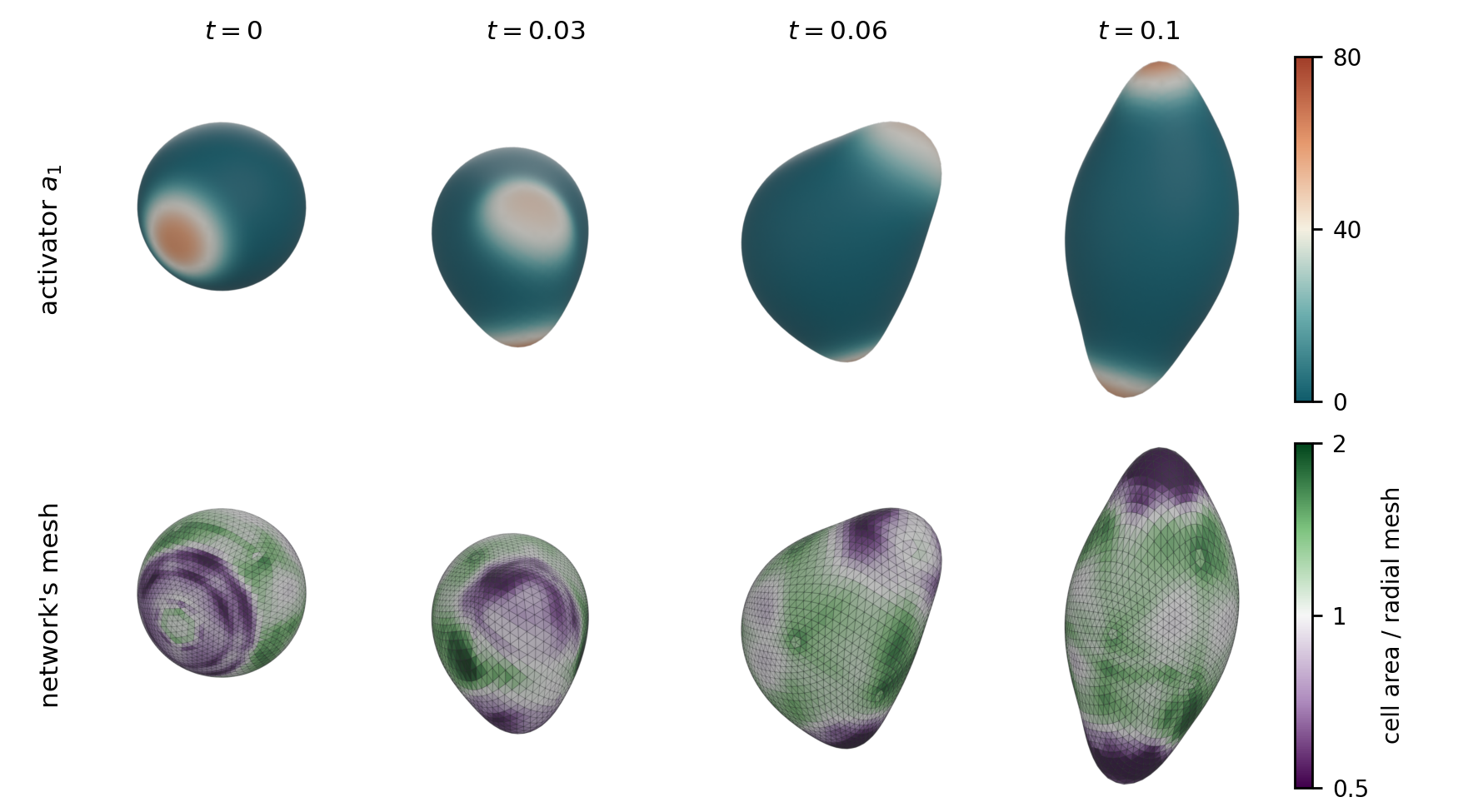}
    \caption{The crawling cell at $t = 0$, $0.03$, $0.06$ and $0.1$: the activator $a_1$ (top) and the network's mesh (bottom), with cells coloured by their area relative to the radial mesh.}
    \label{fig:cell}
\end{figure*}

The reference solution is computed in the same way on a radial mesh with 40962 nodes, with the same time step.
Since each run moves its own membrane, we compare both the activator, by its relative $L^2$ error on the run's own membrane, and the membrane itself, by the largest distance between it and the reference membrane.
On average, the network reduced the error by 43, 52, 48, 41 and 39\% at $t$ = 0.02, 0.04, 0.06, 0.08 and 0.1.
No cell flipped, and the worst cell quality is 0.46. 
For every seed and at every time, the network's membrane is closer to the reference's than the radial mesh's at the same number of nodes is (at $t = 0.1$, at most 0.096 against 0.142).
The radial mesh with 4 times the nodes is 3.8 to 4.9 times more accurate, as second order predicts, which supports the reference.
We show a solution, and its adapted mesh, in \Cref{fig:cell}.

\section{Conclusions and limitations}

We presented a method that learns to relocate the nodes of surface finite element meshes on level-set surfaces.
One pass of the trained network lowers the finite element error on surfaces and problems it was not trained on, at the cost of a few FEM solves.
We showed that ALE can be combined with learned mesh relocation to tackle time-dependent problems without retraining. 

The method needs a level set of the surface. 
While we demonstrate that a learned surface can be used instead, it also means that the speed of the learned representation is paramount to achieve competitive efficiency. As it stands, the approach we use for learned  level sets is not sufficiently fast at evaluation. 
Other approaches may be available. 
Further, for evolving surfaces the surface must stay a level set we can evaluate, and the cell must stay star-shaped about its centre.

We trained on one generic family of manufactured solutions. For specialized applications, it might be beneficial to train on a class of problems more adapted to the types of solution features at hand. 

Finally, we note that the non-tangling condition covers one diffusion step of the 128 in a pass. With $\Delta\tau = 0.1$ it holds on every starting mesh except the coarsest mesh of the thicker torus. 
Over the rest of the pass, only the barrier term in the training loss discourages cells from flipping.

\section*{Acknowledgements}
The authors acknowledge the use of resources provided by the Isambard-AI National AI Research Resource (AIRR). Isambard-AI is operated by the University of Bristol and is funded by the UK Government’s Department for Business, Innovation, Science and Trade (DBIST) via UK Research and Innovation; and the Science and Technology Facilities Council [ST/AIRR/I-A-I/1023].

EJ was funded by the Knut and Alice Wallenberg Foundation grant 2024.0440. CB, and CBS thank the EPSRC programme grant EP/V026259/1.

The authors are grateful for the discussions with Jemma Shipton and Alberto Paganini.

\section{AI use statement}

In this work, we used generative AI tools to implement the method, generate software code and review writing. We have not used generative AI tools to develop the theoretical approach or the conceptual frameworks. We have reviewed all AI-assisted work. We take responsibility for the final content of this work produced with the aid of generative AI.

\bibliography{ref}
\bibliographystyle{icml2025}

\newpage
\appendix
\crefalias{section}{appendix}
\crefalias{subsection}{subappendix}
\onecolumn
\section{Background on surface PDEs and surface FEM theory}
Let $\Gamma \subset \R^3$ be a smooth, compact oriented hypersurface without boundary, namely, for any $x \in \Gamma$, there is an open subset $U_x$ of $ \R^3$ that contains $x$ and a smooth function $\phi_x \in C^\infty(U_x)$ with  nonvanishing gradient on $\Gamma \cap U_x$ such that 
\begin{align*}
	U_x \cap \Gamma = \{y \in U_x: \phi_x(y) = 0\}
\end{align*}

Since $\Gamma$ is smooth, there is a smooth map $\nu\colon \Gamma \to  \R^3$ that assigns to each point $x \in \Gamma$ a unit vector $\nu(x) = \pm \nabla \phi_x /\|\nabla \phi_x\|$ that is normal to $\Gamma$ at $x$. Thus, the normal is known up to sign. 

The tangent space of $\Gamma$ is the set of all vectors that are tangent to $\Gamma$ at a point $x \in \Gamma$, or equivalently, the set of vectors orthogonal to the normal vector,
\begin{align*}
	T_x \Gamma = \{w \in \R^3 : \nu(x) \cdot w = 0\},
\end{align*}
where the inner product is taken in the ambient space $\R^3$.

Note that $\Gamma$ is the boundary of a bounded domain $G \subset \R^3$ where the exterior normal to $\partial G$ agrees with the chosen orientation of $\Gamma$.
The signed distance function $d_s(x)$ from a point $x \in \R^3$ to $\Gamma$ is defined as the signed distance from $x$ to the closest point on $\Gamma$, i.e., 
\begin{align*}
	d_s(x) = \begin{cases}
		\inf_{y \in \Gamma} |x-y|, x \in \R^{3} \setminus G,\\
		-\inf_{y \in \Gamma} |x-y|, x \in G. 
	\end{cases}
\end{align*}
In particular, $d_s(x) <0 $ if $x \in G$.

Note that $\Gamma$ is given as the level set $\{x \in \R^{3}: d_s(x) = 0\}$ and that the normal (with the appropriate choice of sign) is given by the Euclidean gradient of the signed distance function.

In this work, we consider hypersurfaces that are  zero level sets of smooth functions $\phi\colon \R^3 \to \R$.  
\begin{align*}
    \Gamma = \{x \in \R^3 : \phi(x) = 0\}. 
\end{align*}

In the following, let $\nabla_{\Gamma}$ denote the tangential gradient on $\Gamma$. 
As noted in \citet{Dziuk2013}, we can obtain it as a projection of the gradient in the ambient space $\R^3$.
The Laplace--Beltrami operator on $\Gamma$ is denoted by  $\Delta_{\Gamma}$.

We denote by $\mathrm d x$ the surface (Lebesgue) measure on $\Gamma$ and by $L^2(\Gamma)$ the space of square integrable functions on $\Gamma$ with respect to $\mathrm{d} x$.
This space is a Hilbert space when equipped with the inner product 
\begin{align*}
	(u,v) = \int_{\Gamma} u(x)v(x) \mathrm{d} x.
\end{align*}

To formally study  surface FEM, we consider  for instance the bilinear form
\begin{align*}
	\mathcal A(u, v)  = \int_{{\Gamma}} (\mathcal D\nabla_{\Gamma} u) \cdot (\nabla_{\Gamma} v)\mathrm{d}x + \int_{\Gamma} (Vu)v\mathrm{d} x, 
\end{align*}
Here, $\mathcal D$ is a diffusion operator and $V: \Gamma \to \R$ is a potential function. 
We assume that for each $x \in \Gamma$, the operator $\mathcal D(x)\colon T_x \Gamma \to T_x \Gamma$ is a symmetric and positive definite diffusion tensor with smooth coefficients. 
The requirement that $\mathcal D(x)$ should map $[\nu(x)]^\perp$ to itself means that it is a $3 \times 3$ matrix with $\nu(x)$ as its eigenvector. 
The corresponding eigenvalue can without loss of generality be taken as zero, but by positive-definiteness, the remaining eigenvalues should be positive.

The potential $V(x)\in L^\infty(\Gamma)$ is bounded, i.e., there exists a constant $0 < V_+ < \infty$ such that $0 \leq V(x) \leq V_+$ for all $x \in \Gamma$.

Following \citet{Dziuk2013}, by assuming that $A$ is coercive and continuous, i.e., that there are $\delta, M > 0$ such that for all $u, v \in H^{1}({\Gamma})$,
\begin{align*}
	\mathcal{A}(u, u) &\geq \delta \| u \|_{H^{1}({\Gamma})}^2,\\
	| \mathcal{A}(u, v)| &\leq M\| u \|_{H^{1}({\Gamma})} \| v \|_{H^{1}({\Gamma})}.
\end{align*}
the bilinear form gives rise to a self-adjoint, positive definite operator $\mathcal{L}\colon H^{1}(\Gamma) \to H^{-1}(\Gamma)$ defined weakly by 
\begin{align*}
	\mathcal{L}(u)(v) = \mathcal{A}(u,v), \quad u \in H^1(\Gamma), \, v \in H^1(\Gamma).
\end{align*}

Surface finite elements, as introduced by \citet{Dziuk1988}, have the benefit of needing only the mesh $\Gamma_h$. 
All geometric notions are just used for theoretical purposes and do not play a role in the actual implementation of the method.

By $\Gamma_h$ we denote an approximation of~$\Gamma$ by a piecewise polygonal surface consisting of non-degenerate triangles with vertices on~$\Gamma$, where $h$ refers to the size of the largest triangle, defined as its maximal diameter.

For two triangles $T$ and~$\widetilde{T}$, either $\widetilde{T} \cap T=\emptyset$ or $\widetilde{T} \cap T$ is the common edge or vertex. 
Let us denote by $\mathcal{T}_h$ the set of triangles making up the discretized surface~$\Gamma_h$, that is,
\begin{equation*}
	\Gamma_h=\bigcup_{T_j \in \mathcal{T}_h} T_j.
\end{equation*}

By~\citet{Dziuk2013}, the $d_s$ is smooth and for $U= \left\{ x \in \R^3: \left|d_s(x)\right|< \delta\right\} \supset \Gamma$ for some $\delta >0$ small enough, the projection $p\colon U \rightarrow\Gamma$ given by
\begin{equation*}
p(x)=x-d_s(x) \nu(x) 
\end{equation*} 
is onto. When $p(x)$ is restricted to $\Gamma_h \subset U$, it is an isomorphism. 
Therefore, a function $\eta: \Gamma_h \rightarrow \R$ may be lifted to~$\Gamma$ by 
\begin{equation*}
\eta^\ell = \eta \circ p^{-1},
\end{equation*}
Likewise, one can define the \emph{inverse lift} $\varpi^{-\ell}$ of a function $\varpi:\Gamma \rightarrow \R$ as the function that satisfies $(\varpi^{-\ell})^\ell = \varpi$. 

Equipped with the lift, we can express the tangential gradient  $\nabla_{\Gamma_h} \eta$ (understood in a piecewise sense) of a function $\eta: \Gamma_h \to \R$ by
\begin{equation*}
\nabla_{\Gamma_h} \eta(x)=\Pi_h(I-d_s(x)H_s(x))\nabla_{\Gamma}\eta^{\ell}(p(x)).
\end{equation*}
Here $H_s$ is the Hessian of the signed distance function and $\Pi_h$ is the geometric projection onto the tangent plane of $\Gamma_h$, that is, $(\Pi_h)_{ij} = \left(\delta_{i,j}-\nu_{h,i}\nu_{h,j}\right)$
where $\nu_{h,i}$ denotes the outward normal of the $i$-th triangle~$T_i$. 
Equivalently, we have that $\nabla_{\Gamma_h} \eta = \Pi_h \nabla \tilde{\eta}$, where $\tilde{\eta}$ is a continuation of $\eta$ to $\R^3$ and $\nabla$ denotes the Euclidean gradient. 

As a final ingredient in the setup, denote by $\mathrm{d}x_h$ the surface measure on $\Gamma_h$ and by $\sigma_h$ the ratio between $\mathrm{d}x$ and $\mathrm{d}x_h$. There are several important lemmas in \cite{Dziuk2013} that give bounds on $\sigma_h$ as a function of $h$. The important thing to note, though, is that approximating $\sigma_h \sim 1$ induces an error (in $L^\infty$-norm) of order $h^2$, which is something we can live with if we use linear finite elements.

The finite element space $S_h$ is defined by piecewise linear functions on the triangles in $\mathcal{T}_h$, i.e.,
\begin{equation*}
S_h=\left\{\psi_h \in C^0(\Gamma_h): \psi_h|_T \in \mathcal{P}^1(T), T \in \mathcal{T}_h\right\} \not \subset H^1(\Gamma),
\end{equation*}
where $\mathcal{P}^1(T)$ denotes the space of all polynomials of degree at most one.
The lifted finite element space is given by 
\begin{equation*}
S_h^\ell=\left\{\psi_h^\ell: \psi_h \in S_h \right\} \subset H^1(\Gamma). 
\end{equation*}
Here we have a major difference to regular Euclidean FEM: $S_h$ is not a subset of the space where the true solution lives. 
Instead, an approximate solution $U_h \in S_h$ is \emph{lifted} to $\Gamma$, and the error is taken there, i.e., with $u$ denoting a true solution and $U_h$ its SFEM approximation, errors are 
\begin{align*}
    \|u-U_h^\ell\|_{L^2(\Gamma)}. 
\end{align*}
Usually, the fact that the SFEM solution is on a different space than the true solution induces a geometric error.
Under sufficient regularity assumptions ($H^2$ data when working with elliptic problems), the error can be made to behave as $h^2$, i.e., the geometric error is comparable to the SFEM error.
Otherwise, the geometric error may dominate.

 Consider the following weak problem:  Find $u \in H^1(\Gamma)$ such that
\begin{equation}
\label{eq:weak_general}
A(u,v)=L(v) \quad \text{for all } v \in H^1(\Gamma).
\end{equation}
where   $L \colon H^1(\Gamma) \to \R$ is a bounded linear operator. 
Since $A$ takes functions on $\Gamma$, we cannot use it in SFEM straight away. 
Instead, we work with its analogue on $\Gamma_h$, 
\begin{align*}
    A_h(u_h,v_h) = \int_{\Gamma_h} \mathcal{D}^{-\ell} \nabla_{\Gamma_h} u_h \cdot  \nabla_{\Gamma_h} v_h \mathrm{d}x_h + \int_{\Gamma_h} V^{-\ell} u_h v_h \mathrm{d}x_h. 
\end{align*}
Here $u_h,v_h \in S_h$ and $\mathcal{D}^{-\ell} = [\mathcal D_{ij}^{-\ell}]_{i,j = 1}^{3}$.
The corresponding FEM problem is thus to find $u_h \in S_h$ such that 
\begin{equation}
\label{eq:fem}
A_h(u_h,v_h)=L_h(v_h) \quad \text{for all } v_h \in S_h.
\end{equation}
Here, $L_h$ is some suitable approximation of $L$.
It is the quality of this approximation that determines the severity of the geometric error. For a sufficiently smooth right-hand side, interpolation can be used to obtain optimal order of convergence, but, in for instance stochastic settings where regularity typically is lower, see for instance \cite{EJ1,JKL22}, the geometric error typically leads to a loss of convergence order. 

\section{Implementation details}
\label{sec:app:details}
\subsection{Network details}
As done by \citet{rowbottom_adaptive2025}, we use the SELU activation
\begin{align*}
    \sigma(x) =\begin{cases}
         \lambda x ~\text{  if } x >0 \\
        \lambda\alpha(e^x - 1) ~\text{ if } x\leq 0,
    \end{cases}
\end{align*}
where $\lambda$ and $\alpha$ are chosen to preserve the mean and variance of a standard normal distribution. 
In all experiments, we use $L = 4$, $N = 32$, $\Delta\tau = 0.1$, $N_H = 6$, $c = 128$.

The first encoder is an MLP with widths $6 \to 64 \to 64 \to 15$ and SELU after each layer, followed by the edge length $|\cz_j - \cz_i|$ as the 16th entry.

The second encoder processes $(\cz_i, m_i)$ using a two-layer MLP ($4 \to 64 \to 64$ with GELU activations). This is followed by two 3D shifted-window Transformer blocks (as described in \Cref{sec:network}), using cubic windows of side length $s = h\sqrt{32\sqrt{3}}$ in the first block and windows shifted by $s/2$ in the second. Each block applies Pre-LayerNorm, multi-head self-attention within each cube ($4$ heads with a learned per-head scale), and a second LayerNorm before the residual addition. This is followed by a feed-forward network ($64 \to 256 \to 64$ with GELU and LayerNorm) with a weighted residual connection. Finally, an output MLP ($64 \to 64 \to 16$ with GELU) projects the features to the target dimension. 
During training, a dropout rate of $0.1$   is applied.

\subsection{Computation of starting meshes}
\label{sec:app:details:compute_mesh}
The bumpy genus $0$ surfaces are given by 
\begin{align*}
    \phi(x) = |y| - \big(1 + \varepsilon\,Y(Ry/|y|)\big),
\end{align*}
where $\varepsilon>0$ is some number, $Y$ is a spherical harmonic, $R$ is a uniformly chosen random orthogonal matrix and $y = (x_1/a_1, x_2/a_2, x_3/a_3)$, where $a_1, a_2, a_3 > 0$ are semi-axes, so that for $\varepsilon = 0$ the level set is the ellipsoid $x_1^2/a_1^2 + x_2^2/a_2^2 + x_3^2/a_3^2 = 1$.
To obtain meshes on them, we use Firedrake's icosahedral sphere mesh with 642, 2562 or 10242 nodes. 
This is retracted onto the bumpy surface, and is then made uniform by running Huang's method with a constant monitor and one equilateral reference cell of the mean area, plus the orientation barrier. We run 3000 Adam steps with learning rate $2\cdot10^{-3}$ and retract the nodes after every step.
The torus meshes are built from rings of nodes around the axis of the torus, placed at equal angles around the tube.
Each ring's node count is proportional to its circumference, so that the cells have nearly equal areas and nearly equilateral shapes.
Neighbouring rings are offset by half a node spacing and joined by a band of triangles.

\section{Note on the use of Firedrake}

All finite element computations use Firedrake \citep{FiredrakeUserManual} on immersed meshes, that is, triangle meshes with node coordinates in $\R^3$.
The gradient of the error with respect to the node positions is computed with pyadjoint \citep{Mitusch2019}.

\section{Arbitary Lagrangian-Euler details}
\label{sec:app_time_dep}

Consider the time-dependent problem $\partial_t u + \mathcal A u = f$ on $\Gamma$, where $\partial_t u$ is the time derivative at a fixed point of $\Gamma$, and let $\mathcal a(\cdot,\cdot)$ be the bilinear form corresponding to $\mathcal{A}$.

At each time step $t_n$, the monitor $m^n$ of the current FEM solution $U_h^n$ on $\cZ^n$ is interpolated onto the
starting mesh $\cZ^0$. We denote the interpolated monitor by $I_0 m^n$. The interpolated monitor is fed into the network to deform the initial mesh, via $\cZ^{n+1} = \mathcal{N}_\theta(\cZ^0,I_0 m^n)$.

However, this means that the solution has to follow a moving mesh. As the nodes $\cz_j(t)$ move, so does the discrete surface $\Gamma_h(t)$, the union of the flat triangles with corners $\cz_j(t)$. We denote by $\psi_j(\cdot, t)$ the SFEM basis function of node $j$ on $\Gamma_h(t)$, so that $\psi_j(\cz_k(t), t) = \delta_{jk}$. 
The mesh velocity is the vector-valued finite element function
\begin{align*}
    w_h = \sum_{j} \dot \cz_j \psi_j .
\end{align*}
Consider now the FEM solution
\begin{align*}
    U_h(x,t) = \sum_{j} U_j(t) \psi_j(x,t).
\end{align*}
 It holds that
\begin{align*}
    \frac{\mathrm{d}}{\mathrm{d}t} U_h(x(t),t) = \sum_j \dot U_j(t) \psi_j(x(t),t).
\end{align*}
Given a path $\cy(t) \in \Gamma$ with velocity $w = \dot \cy \in T_{\cy(t)}\Gamma$, such as the path of a node,
the exact solution satisfies
\begin{align*}
    \frac{\mathrm{d}}{\mathrm{d}t} u(\cy(t),t) = \partial_t u + w \cdot \nabla_\Gamma u,
\end{align*}
meaning that
\begin{align*}
    \frac{\mathrm{d}}{\mathrm{d}t} u(\cy(t), t) - w\cdot\nabla_\Gamma u + \mathcal A u = f.
\end{align*}
We discretise this in space by replacing $\frac{\mathrm{d}}{\mathrm{d}t} u(\cy(t),t)$ with $\sum_j \dot U_j\psi_j$,
$w\cdot\nabla_\Gamma u$ with $w_h\cdot\nabla_{\Gamma_h}U_h$, $\mathcal a$ with its counterpart $\mathcal a_h$ on
$\Gamma_h(t)$ and $f$ with an approximation $f_h$ on $\Gamma_h(t)$, and testing against the basis functions on
$\Gamma_h(t)$.
This gives the evolution of the FEM nodal values,
\begin{align*}
    M\dot U - WU + AU = F,
\end{align*}
where $M_{ij} = (\psi_j, \psi_i)_{L^2(\Gamma_h(t))}$,
$W_{ij} = (w_h\cdot\nabla_{\Gamma_h}\psi_j,\ \psi_i)_{L^2(\Gamma_h(t))}$, $A_{ij} = \mathcal a_h(\psi_j, \psi_i)$ and
$F_i = (f_h, \psi_i)_{L^2(\Gamma_h(t))}$.

We discretise in time with the second-order backward differentiation formula (BDF2).
First, each step computes the new mesh $\cZ^{n+1}$ from $U^n$ and then the nodal values $U^{n+1}$ on it.
With $M^{n+1}$, $A^{n+1}$, $W^{n+1}$ and $F^{n+1}$ assembled on $\cZ^{n+1}$,
\begin{align*}
    &M^{n+1}\,\frac{3U^{n+1} - 4U^n + U^{n-1}}{2\Delta t}
    \\
    &\qquad +\big(A^{n+1} - W^{n+1}\big)U^{n+1} = F^{n+1}.
\end{align*}
Here $U^n$ and $U^{n-1}$ are the nodal values computed on the earlier meshes, used without change, since each node
keeps its value as it moves.
The mesh velocity in $W^{n+1}$ is given by the same formula applied to the node positions,
$\dot\cz_j = (3\cz_j^{n+1} - 4\cz_j^n + \cz_j^{n-1})/(2\Delta t)$.
The first step is a backward Euler step, since only $\cZ^0$ and $\cZ^1$ exist:
$M^1(U^1 - U^0)/\Delta t + (A^1 - W^1)U^1 = F^1$, with $\dot\cz_j = (\cz_j^1 - \cz_j^0)/\Delta t$.

Terms of $f$ that are nonlinear in $u$ are evaluated at the extrapolation $U^* = 2U^n - U^{n-1}$ (at $U^0$ in the
first step), which differs from $U^{n+1}$ by $O(\Delta t^2)$, so that each step requires a single linear solve.
When these terms are stiff, we add $S\,M^{n+1}(U^{n+1} - U^*)$ to the left-hand side, which changes the scheme by
$O(S\Delta t^2)$ and damps the stiff part.

On an evolving surface $\Gamma(t) = \{\phi(\cdot,t) = 0\}$, the points of the surface move with the velocity
$v = V\nu$, $V = -\partial_t\phi/|\nabla\phi|$, consider 
$\partial^\bullet u + u\nabla_\Gamma\cdot v + \mathcal A u = f$ on $\Gamma(t)$, with $\partial^\bullet$ the
material derivative.
The nodes are kept on $\Gamma(t)$, so along a node path with velocity $w$,
$\frac{\mathrm{d}}{\mathrm{d}t} u(\cy(t),t) = \partial^\bullet u + (w - v)\cdot\nabla_\Gamma u$, and the same
derivation gives
\begin{align*}
    M\dot U - WU + NU + AU = F,
\end{align*}
with $w_h - v_h$ in place of $w_h$ in $W$, $v_h$ the interpolant of $v$, and
$N_{ij} = ((\nabla_{\Gamma_h}\cdot v_h)\,\psi_j, \psi_i)_{L^2(\Gamma_h(t))}$. For $v = 0$ this is the scheme above. 
At each step the network moves a mesh on $\Gamma(t_{n+1})$ that plays the role of the starting mesh, retracting onto
$\Gamma(t_{n+1})$.

\section{Benchmark methods}
\label{sec:app_classics}
For Monge--Amp\`ere we use the code of \citet{McRae2018}, ported to the current Firedrake and otherwise unchanged. On the landscapes, both methods are scored against the reference with 40962 nodes.
For Huang's method we take $\theta = 1/3$, $p = 3/2$ and the starting mesh as the reference mesh, and minimise the functional with Adam at learning rate $2\cdot10^{-3}$, retracting the nodes onto $\Gamma$ after every step and adding the orientation barrier, until it decreases by less than $10^{-4}$ relative over $200$ steps, or for at most $4000$ steps.
\section{Proof of \Cref{th:non_tangle}}
\label{app:proof}
In this section, we prove the non-tangling theorem \ref{th:non_tangle}. 
Let $K$ be a cell with nodes $a, b, c \in \Gamma$ and $o_K$ as in \eqref{eq:sign_orient}.
\begin{theorem}
    \label{th:non_tangle_app}
    Assume that on a neighbourhood $U$ of $\Gamma$ there are constants $g$ and $M$ such that $|\nabla\phi(x)| \ge g > 0$ and $\|\nabla^2\phi(x)\|_2 \le M$ for all $x \in U$, with $\|\cdot\|_2$ the spectral norm, and set $\kappa = M/g$.
    Let $L_i = \max_{j \in \mathcal{N}(i)} |\cz_j-\cz_i|$ be the longest edge at node $i$, $e_1 = |b-a|$, $e_2 = |c-a|$ and $\delta_K = \Delta\tau \max_{i \in \{a,b,c\}} L_i(1+\kappa L_i\Delta\tau)$.
    Assume that $\kappa L_i\Delta\tau \le 1$ for $i \in \{a,b,c\}$ and that $U$ contains every point within distance $\delta_K$ of $\Gamma$.
    If
    \begin{align*}
        o_K > 2\delta_K (e_1+e_2) + 4\delta_K^2 + \kappa \delta_K(e_1+2\delta_K)(e_2+2\delta_K),
    \end{align*}
    then for any attention weights $\bar\alpha_{ij} \ge 0$ with $\sum_j \bar\alpha_{ij} = 1$, the cell after one diffusion step, with nodes $a', b', c'$, has $o_K' = [(b'-a')\times(c'-a')]\cdot\nu(c') > 0$.
\end{theorem}
  \begin{proof}
  Let $i \in \{a, b, c\}$ be a corner of the cell $K$.
A mesh movement step is of the form
\begin{align*}
    \cz_i' = R(\cz_i + s_i), \qquad s_i = \Delta\tau\,\Pi_i \sum_{j \in \mathcal{N}(i)} \bar{\alpha}_{ij} (\cz_j-\cz_i),
\end{align*}
where $R$ is the retraction.
Since $\Pi_i$ is an orthogonal projection, $|\Pi_i x| \le |x|$ for every $x \in \R^3$, and since the weights are nonnegative and sum to one,
\begin{align*}
    |s_i| \leq \Delta\tau \sum_{j \in \mathcal{N}(i)} \bar{\alpha}_{ij} |\cz_j-\cz_i| \leq L_i \Delta\tau \sum_{j \in \mathcal{N}(i)} \bar{\alpha}_{ij} = L_i \Delta\tau.
\end{align*}
Since $s_i$ is tangent to $\Gamma$ at $\cz_i$, $\nabla\phi(\cz_i)\cdot s_i = 0$, where $\nabla$ is the Euclidean gradient, not the tangential one.
The segment from $\cz_i$ to $\cz_i + s_i$ lies within distance $|s_i| \le L_i\Delta\tau \le \delta_K$ of $\cz_i \in \Gamma$, hence in $U$.
Since also $\phi(\cz_i) = 0$, Taylor's theorem gives, for some $\xi$ on this segment,
\begin{align*}
    \phi(\cz_i + s_i) = \frac{1}{2} s_i^\top \nabla^2 \phi(\xi) s_i,
\end{align*}
so 
\begin{align}
    \label{eq:phi_move}
    |\phi(\cz_i + s_i)| \leq \frac{1}{2}M|s_i|^2.
\end{align}

We now check how far the retraction can carry a node.
First, one Newton step from a point $\cy$ is
\begin{align*}
    d = -\phi(\cy)\frac{\nabla\phi(\cy)}{|\nabla\phi(\cy)|^2}.
\end{align*}
We need to show two things: that each Newton iterate remains in $U$, and that the Newton iterations contract under the step size assumption.

Under the assumption that we are in $U$, we have that $\nabla \phi(\cy) \cdot d = -\phi(\cy)$, and since $|\nabla\phi(\cy)| \ge g$,
\begin{align*}
    |d| = \frac{|\phi(\cy)|}{|\nabla\phi(\cy)|} \leq \frac{|\phi(\cy)|}{g}.
\end{align*}
If the segment from $\cy$ to $\cy + d$ lies in $U$, we obtain by Taylor's theorem,
\begin{align*}
    |\phi(\cy + d)| \leq \frac{M}{2}|d|^2 \le \frac{M}{2g^2}|\phi(\cy)|^2.
\end{align*}

Let now $\cy_0 = \cz_i + s_i$ and denote by $\cy_n$ the $n$th Newton iterate.
Likewise, $d_n = \cy_{n+1}-\cy_n$ is the $n$th Newton step.
Inserting \Cref{eq:phi_move}, we obtain that
\begin{align}
    \label{eq:quarter}
    \frac{M}{2g^2}|\phi(\cy_0)| \leq \frac{\kappa^2|s_i|^2}{4} \leq \frac{1}{4},
\end{align}
where we in the final step used that $|s_i| \le L_i\Delta\tau$ and the assumption that $\kappa L_i\Delta\tau \le 1$.

We have just shown that if the segment from $\cy_0$ to $\cy_1$ lies in $U$, then
\begin{align*}
    |\phi(\cy_1)| \leq \frac{M}{2g^2}|\phi(\cy_0)|^2.
\end{align*}
Moreover, we have by the above that $\cy_0 \in U$, so that
\begin{align*}
    |\cy_1-\cz_i| \leq |d_0|+ |s_i| \leq \frac{|\phi(\cy_0)|}{g} + |s_i| \leq \frac{1}{2g} M|s_i|^2 + |s_i| \leq \frac{\kappa}{2} (L_i \Delta \tau)^2 + L_i \Delta \tau \leq L_i \Delta \tau (1+ \kappa L_i \Delta \tau) \leq \delta_K,
\end{align*}
so that $\cy_1$ (and $\cy_0$) lie in $U$, along with the line segment between them.

Assume now that for some integer $k \geq 0$, the points $\cy_0, \cy_1, \ldots, \cy_k$ and the line segments between them lie in $U$, and that for all $j \leq k$,
\begin{align}
    \label{eq:induction_stuff}
    |\phi(\cy_j)| \leq \left(\frac{M}{2g^2}|\phi(\cy_0)| \right)^{2^j-1}|\phi(\cy_0)|.
\end{align}
First, since $2^j - 1 \ge j$, \Cref{eq:quarter} gives
\begin{align*}
    |\cy_{k+1}-\cz_i| &\leq |s_i| + \sum_{j=0}^k |d_j| \leq |s_i| + \frac{1}{g}\sum_{j=0}^k |\phi(\cy_j)| \leq |s_i| + \frac{1}{g} \sum_{j=0}^k \left(\frac{M}{2g^2}|\phi(\cy_0)| \right)^{2^j-1}|\phi(\cy_0)| \\
    &\leq |s_i| + \frac{|\phi(\cy_0)|}{g}\sum_{j \ge 0}\left(\frac14\right)^j = |s_i| + \frac43\frac{|\phi(\cy_0)|}{g} \leq |s_i| + \frac23\kappa|s_i|^2 \leq L_i\Delta\tau(1 + \kappa L_i\Delta\tau) \leq \delta_K,
\end{align*}
so $\cy_{k+1}$ and the segment from $\cy_k$ to $\cy_{k+1}$ lie in $U$.
Then, we have that
\begin{align*}
    |\phi(\cy_{k+1})| \le \frac{M}{2g^2}|\phi(\cy_k)|^2 \le \frac{M}{2g^2}\left(\frac{M}{2g^2}|\phi(\cy_0)|\right)^{2^{k+1}-2}|\phi(\cy_0)|^2 = \left(\frac{M}{2g^2}|\phi(\cy_0)|\right)^{2^{k+1}-1}|\phi(\cy_0)|,
\end{align*}
meaning that by induction, it holds that \Cref{eq:induction_stuff} is true for all integers $k \geq 0$.
In particular, by \Cref{eq:quarter}, $|\phi(\cy_n)| \leq \left(\frac{1}{4}\right)^{2^n-1}|\phi(\cy_0)|$.
Every iterate lies within $\delta_K$ of $\cz_i$, so $|\cz_i' - \cz_i| \le \delta_K$, where $\cz_i'$ is the iterate at which the retraction stops.

We now consider the edges.
Let $b' - a' = (b - a) + r_1$ and let $c' - a' = (c - a) + r_2$, where $r_1 = (b' - b) - (a' - a)$ and $r_2 = (c' - c) - (a' - a)$.
Note that by the previous step, $|a'-a| \leq \delta_K$ and likewise for the other corners.
We have that
\begin{align*}
    \left[(b'-a')\times(c'-a')\right]\cdot\nu(c) = o_K + \left[(b-a)\times r_2\right]\cdot\nu(c) + \left[r_1\times(c-a)\right]\cdot\nu(c) + \left[r_1\times r_2\right]\cdot\nu(c).
\end{align*}
As $|\nu(c)| = 1$, it holds for all vectors $x, y$ that $|(x \times y)\cdot \nu(c)| \leq |x||y|$, so that
\begin{align*}
    \left[(b'-a')\times(c'-a')\right]\cdot\nu(c) \geq o_K - |b-a|\,|r_2| - |c-a|\,|r_1| - |r_1|\,|r_2|.
\end{align*}
Further, by the previous step, we have that $|r_1| \leq |b'-b|+|a'-a| \leq 2\delta_K$ and likewise for $r_2$.
We conclude that
\begin{align*}
    \big[(b' - a')\times(c' - a')\big]\cdot\nu(c) \ge o_K - 2\delta_K(e_1 + e_2) - 4\delta_K^2.
\end{align*}
Note that on $U$, $\nabla \nu = (I - \nu\nu^\top)\nabla^2\phi/|\nabla\phi|$ has norm at most $\kappa$. 
As the segment between $c$ and $c'$ lies in $U$, it holds that 
$|\nu(c') - \nu(c)| \le \kappa|c' - c| \le \kappa\delta_K$.
Further, using the bounds $|b' - a'| \le e_1 + 2\delta_K$ and $|c' - a'| \le e_2 + 2\delta_K$, we obtain that 
\begin{align*}
   \left|\left[(b' - a')\times(c' - a')\right]\cdot\left(\nu(c') - \nu(c)\right)\right| \le \kappa\,\delta_K(e_1 + 2\delta_K)(e_2 + 2\delta_K).
\end{align*}
Thus, as \begin{align*}
    o_K' = \left[(b' - a')\times(c' - a')\right]\cdot\nu(c) + \left[(b' - a')\times(c' - a')\right]\cdot\left(\nu(c') - \nu(c)\right),
\end{align*}
we see by the above  that $o_K'$ is at least 
\begin{align*}
    o_K - 2\delta_K(e_1 + e_2) - 4\delta_K^2 - \kappa\delta_K(e_1 + 2\delta_K)(e_2 + 2\delta_K),
\end{align*}
and by assumption, this is positive. 
\end{proof}

\section{Additional experiments}
We collect here some additional experiments. 
\subsection{Refinement study}
\begin{figure}
    \centering
    \includegraphics[width=0.5\linewidth]{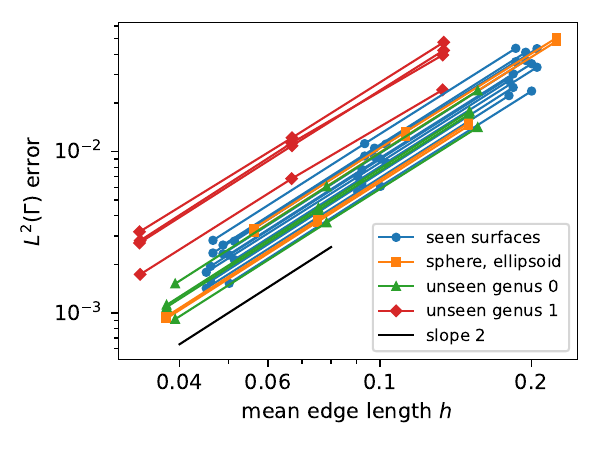}
    \caption{$L^2(\Gamma)$ error of the solver against the mean edge length $h$, one line per surface and test problem. The black line has slope 2.}
    \label{fig:refinment}
\end{figure}

We solve two test problems per surface on the meshes with 642, 2562 and 10242 nodes, and on the tori with 1056 to 1728, 4224 to 6912 and 17095 to 27648 nodes.
We expect the error to decrease as $h^2$, with $h$ the mean edge length.
The observed rates between consecutive meshes are $1.81$ to $2.01$ on all $12$ surfaces (\Cref{fig:refinment}). The two lowest are on the thicker torus, between its two coarsest meshes. 
\subsection{Ablations}
We here ablate the settings of the network. 
\Cref{tab:ablations} compares the network with the same network trained with one choice changed.
The most important thing to note is the monitor has the most impact, without it, the error reduction falls by 46 to 61 percentage points, and without the two encoders by 3.4 to 5.8.
Without the equidistribution term, cells do flip on the torus. 
Most other choices change the result by less than the spread between seeds.
\begin{table*}[t]
\caption{Gain in error reduction, percentage points, of each choice of the network over the alternative in brackets, paired seed by seed over 5 seeds. Mean $\pm$ 95\% interval.}
\label{tab:ablations}
\centering
\small
\begin{tabular}{lcccc}
\toprule
Choice (alternative) & Seen $\uparrow$ & Sphere, ellipsoid $\uparrow$ & Unseen genus 0 $\uparrow$ & Unseen genus 1 $\uparrow$ \\
\midrule
\multicolumn{5}{l}{\emph{Inputs}} \\
\quad monitor as input (none) & 51.1 $\pm$ 2.0 & 48.5 $\pm$ 3.6 & 46.1 $\pm$ 2.2 & 61.1 $\pm$ 7.3 \\
\quad position and monitor only (all inputs) & 0.3 $\pm$ 1.0 & 0.5 $\pm$ 1.8 & 0.9 $\pm$ 1.4 & 0.0 $\pm$ 1.2 \\
\multicolumn{5}{l}{\emph{Encoders}} \\
\quad first and second encoders (none) & 4.8 $\pm$ 0.9 & 5.8 $\pm$ 0.9 & 4.8 $\pm$ 1.1 & 3.4 $\pm$ 1.2 \\
\quad attention in windows (over all nodes) & $-$0.1 $\pm$ 1.8 & $-$0.3 $\pm$ 2.1 & 0.5 $\pm$ 2.8 & 0.3 $\pm$ 1.6 \\
\multicolumn{5}{l}{\emph{Layers and steps}} \\
\quad 4 layers $\times$ 32 steps ($2 \times 64$) & 1.6 $\pm$ 1.3 & 2.1 $\pm$ 1.2 & 2.5 $\pm$ 2.2 & 2.4 $\pm$ 1.3 \\
\quad 4 layers $\times$ 32 steps ($8 \times 16$) & 0.2 $\pm$ 1.6 & $-$0.0 $\pm$ 1.3 & 1.1 $\pm$ 3.5 & $-$0.1 $\pm$ 1.7 \\
\quad 32 steps per layer (16) & 1.9 $\pm$ 1.4 & 2.7 $\pm$ 1.5 & 2.2 $\pm$ 2.4 & 1.0 $\pm$ 1.5 \\
\quad 32 steps per layer (64) & $-$0.9 $\pm$ 1.1 & $-$1.3 $\pm$ 0.9 & $-$0.8 $\pm$ 2.4 & 0.8 $\pm$ 2.2 \\
\multicolumn{5}{l}{\emph{Regularisers}} \\
\quad $w_{\mathrm{eq}} = 10^{-3}$ ($10^{-2}$) & 15.2 $\pm$ 2.2 & 13.2 $\pm$ 1.9 & 14.3 $\pm$ 2.8 & 17.3 $\pm$ 2.1 \\
\quad $w_{\mathrm{eq}} = 10^{-3}$ ($10^{-4}$) & $-$3.7 $\pm$ 3.6 & $-$1.4 $\pm$ 4.6 & $-$2.3 $\pm$ 4.0 & 0.4 $\pm$ 6.5 \\
\quad $\alpha = 5$ (20) & 2.5 $\pm$ 2.7 & 3.3 $\pm$ 2.2 & 10.2 $\pm$ 8.1 & 2.0 $\pm$ 2.4 \\
\quad $\alpha = 5$ (1) & 3.1 $\pm$ 0.9 & 2.2 $\pm$ 1.7 & 2.9 $\pm$ 0.7 & 3.2 $\pm$ 2.0 \\
\quad both regularisers (neither) & 19.7 $\pm$ 24.8 & 11.8 $\pm$ 14.3 & 8.6 $\pm$ 14.2 & 55.8 $\pm$ 65.9 \\
\quad equidistribution (none) & 4.0 $\pm$ 4.7 & 0.8 $\pm$ 6.6 & 1.2 $\pm$ 5.4 & 33.0 $\pm$ 46.7 \\
\quad barrier (none) & 0.5 $\pm$ 0.5 & 0.7 $\pm$ 1.2 & 0.5 $\pm$ 1.5 & 0.7 $\pm$ 1.4 \\
\quad $w_{\mathrm{bar}} = 0.1$ (0.01) & 0.2 $\pm$ 0.6 & 0.2 $\pm$ 0.5 & 0.3 $\pm$ 1.2 & $-$0.1 $\pm$ 0.5 \\
\quad $w_{\mathrm{bar}} = 0.1$ (1) & 0.4 $\pm$ 1.1 & 1.1 $\pm$ 0.8 & 0.6 $\pm$ 1.9 & 0.3 $\pm$ 1.1 \\
\quad $\varepsilon = 0.2$ (0.1) & 0.6 $\pm$ 0.7 & 1.0 $\pm$ 1.3 & 0.4 $\pm$ 0.9 & 0.2 $\pm$ 1.0 \\
\quad $\varepsilon = 0.2$ (0.4) & 1.9 $\pm$ 1.0 & 1.9 $\pm$ 1.4 & 1.5 $\pm$ 1.2 & 3.1 $\pm$ 2.1 \\
\multicolumn{5}{l}{\emph{Optimiser}} \\
\quad learning rate $10^{-3}$ ($3\cdot10^{-4}$) & 1.4 $\pm$ 0.5 & 1.8 $\pm$ 0.9 & 1.1 $\pm$ 0.8 & 0.6 $\pm$ 0.2 \\
\quad learning rate $10^{-3}$ ($3\cdot10^{-3}$) & 0.8 $\pm$ 0.4 & 0.7 $\pm$ 0.9 & 2.1 $\pm$ 0.6 & 3.9 $\pm$ 5.3 \\
\quad clipping at 1 (none) & 0.4 $\pm$ 0.6 & 0.9 $\pm$ 1.2 & 1.4 $\pm$ 0.8 & 0.8 $\pm$ 1.1 \\
\quad clipping at 1 (0.1) & $-$0.1 $\pm$ 0.6 & $-$0.1 $\pm$ 1.3 & $-$0.1 $\pm$ 2.1 & 0.5 $\pm$ 1.3 \\
\multicolumn{5}{l}{\emph{Network}} \\
\quad width 128 (64) & 0.7 $\pm$ 1.2 & 0.6 $\pm$ 0.5 & 0.4 $\pm$ 2.5 & 0.4 $\pm$ 0.9 \\
\quad width 128 (256) & 0.9 $\pm$ 1.8 & 1.1 $\pm$ 1.7 & 1.1 $\pm$ 1.4 & 0.9 $\pm$ 1.7 \\
\quad 6 heads (4) & 0.6 $\pm$ 2.2 & 1.4 $\pm$ 2.9 & 1.4 $\pm$ 2.1 & 0.7 $\pm$ 2.3 \\
\quad 6 heads (8) & 0.3 $\pm$ 1.2 & 0.6 $\pm$ 1.3 & 0.2 $\pm$ 1.1 & 0.1 $\pm$ 1.3 \\
\multicolumn{5}{l}{\emph{Training starts}} \\
\quad graded starts (uniform only) & $-$0.7 $\pm$ 2.0 & 2.1 $\pm$ 1.8 & 2.5 $\pm$ 1.3 & 3.0 $\pm$ 2.3 \\
\quad graded 1 in 2 (1 in 4) & 0.3 $\pm$ 2.6 & 0.6 $\pm$ 2.5 & 1.2 $\pm$ 3.0 & 1.0 $\pm$ 3.0 \\
\quad graded 1 in 2 (3 in 4) & 1.1 $\pm$ 1.6 & 0.9 $\pm$ 1.4 & 1.2 $\pm$ 3.8 & 1.9 $\pm$ 4.1 \\
\quad 3 graded meshes per problem (1) & 0.8 $\pm$ 2.8 & 1.1 $\pm$ 1.4 & 0.4 $\pm$ 2.4 & 1.4 $\pm$ 1.0 \\
\bottomrule
\end{tabular}
\end{table*}

\subsection{Landscape by potential type}
It is interesting to split the landscape function results (see \Cref{tab:landscapes}) by potential type. 
The first type chooses the weights $v_k$ to randomly be either $0$ or $400$ on $80$ patches, and the second chooses it uniform in $[0,400]$ in $300$ patches.
The network lowers the error for both kinds at every mesh size, more for the potential with two values. We split \Cref{tab:landscapes} by potential type in \Cref{tab:landscapes_type}.
\begin{table}[t]
\caption{The landscape problem by kind of potential. Error reduction, \%, mean $\pm$ 95\% interval over 10 seeds. Node counts for genus 0, tori as in \Cref{tab:landscapes}.}
\label{tab:landscapes_type}
\centering
\small
\begin{tabular}{lllccc}
\toprule
Potential & Nodes & Network & Sphere, ellipsoid $\uparrow$ & Unseen genus 0 $\uparrow$ & Unseen genus 1 $\uparrow$ \\
\midrule
\rowcolor[gray]{0.92}Two values & 642 & Ours & 10.7 $\pm$ 1.9 & 5.9 $\pm$ 1.3 & 21.6 $\pm$ 1.1 \\
 &  & Control & $-$1.9 $\pm$ 1.2 & $-$2.1 $\pm$ 1.1 & 1.0 $\pm$ 1.5 \\
\rowcolor[gray]{0.92} & 2562 & Ours & 24.7 $\pm$ 1.4 & 19.5 $\pm$ 1.1 & 32.9 $\pm$ 1.5 \\
 &  & Control & $-$0.9 $\pm$ 0.8 & $-$0.2 $\pm$ 0.6 & 4.2 $\pm$ 1.6 \\
\rowcolor[gray]{0.92} & 10242 & Ours & 29.5 $\pm$ 1.7 & 21.1 $\pm$ 1.8 & 35.1 $\pm$ 0.9 \\
 &  & Control & $-$0.6 $\pm$ 0.3 & $-$0.2 $\pm$ 0.2 & 6.2 $\pm$ 0.6 \\
\midrule
\rowcolor[gray]{0.92}Uniform & 642 & Ours & 6.3 $\pm$ 1.3 & 3.4 $\pm$ 1.3 & 12.0 $\pm$ 1.0 \\
 &  & Control & $-$6.9 $\pm$ 2.1 & $-$4.7 $\pm$ 1.2 & 0.1 $\pm$ 1.8 \\
\rowcolor[gray]{0.92} & 2562 & Ours & 10.7 $\pm$ 0.8 & 8.8 $\pm$ 0.8 & 20.1 $\pm$ 0.6 \\
 &  & Control & $-$3.5 $\pm$ 1.0 & $-$2.2 $\pm$ 0.8 & 4.7 $\pm$ 1.6 \\
\rowcolor[gray]{0.92} & 10242 & Ours & 17.7 $\pm$ 1.3 & 13.7 $\pm$ 1.4 & 26.0 $\pm$ 1.4 \\
 &  & Control & $-$0.8 $\pm$ 0.3 & $-$0.8 $\pm$ 0.3 & 6.8 $\pm$ 1.0 \\
\bottomrule
\end{tabular}
\end{table}

\subsection{Validation of numerical solves}
The time stepping of \Cref{sec:time_dep} converges at rates $1.91$ and $1.99$ on the pulsating ellipsoid of \citet{Dziuk2007}, which has a known solution, on meshes with 162, 642 and 2562 nodes with $\Delta t$ halved with $h$.
The references of the excitable wave, the crawling cell and Spot are accurate enough to score against: four times as many nodes make the error 3.8 to 4.9 times smaller, as expected from $h^2$ convergence.

\end{document}